\documentclass[11pt]{article}
\usepackage[letterpaper,margin=1in]{geometry}
\usepackage[T1]{fontenc}
\usepackage{times}
\usepackage{natbib}
\usepackage{hyperref}
\usepackage{url}
\usepackage{graphicx}
\usepackage{microtype}
\usepackage{booktabs}
\usepackage{tabularx}
\usepackage{multirow}
\usepackage{amsmath, amssymb, amsthm}
\usepackage{mathtools}
\usepackage{enumitem}
\usepackage{caption}
\usepackage{subcaption}
\hypersetup{hidelinks}
\usepackage{needspace}
\usepackage{placeins} %
\usepackage{dblfloatfix} %
\usepackage[bottom]{footmisc}
\title{TRACE: Temporal Relevance Attribution for Clinical Explanations}

\newtheorem{proposition}{Proposition}

\author{
He-Kai Cheng \\
Department of Electrical Engineering\\
National Taiwan University\\
\texttt{b12901170@ntu.edu.tw}
\and
Joyce Tzu-Yu Liu \\
Department of Electrical Engineering\\
National Taiwan University\\
\texttt{joyliu@ntu.edu.tw}
}

\newcommand{\code}[1]{\texttt{#1}}

\date{}
\usepackage{xcolor}
\usepackage{float}

\begin{document}
\raggedbottom

\maketitle

\begin{abstract}
Irregularly sampled multivariate clinical time series are central to intensive care unit (ICU) risk prediction, yet deployable models must be both highly accurate and faithfully interpretable. Practitioners currently face a sharp trade-off: inherently interpretable architectures often rely on heuristic attention mechanisms without strict faithfulness guarantees, while rigorous post-hoc methods such as Integrated Gradients incur prohibitive computational costs. We introduce Temporal Relevance Attribution for Clinical Explanations (TRACE), a framework that resolves this tension through architecture-attribution co-design, achieving top predictive performance together with single-pass, mathematically exact attribution. TRACE structurally reduces to an affine map for any fixed input, enabling a single backward pass to exactly decompose the prediction logit into signed per-variable, per-timestep contributions with a completeness gap at floating-point round-off; its temporal coefficients are unique, with no reference input or linearization rule to choose. On PhysioNet-2012, PhysioNet-2019, and MIMIC-III, TRACE achieves the best AUROC and AUPRC among interpretable models and the highest AUPRC of all baselines. Under a graded remove-and-retrain evaluation (gROAR) that sweeps retention budgets with trend and equivalence testing, TRACE is the only interpretable model whose ranking beats a random mask at every budget, and perturbation tests without retraining confirm its ranking. Its top-$k$ degradation is comparable to that of Integrated Gradients, yet it runs 49--78$\times$ faster and preserves machine-precision faithfulness, with a mean relative completeness gap below $10^{-13}$ in double precision. Together, these results show that predictive accuracy, attribution faithfulness, and computational efficiency need not be traded off in clinical time-series modeling.
\end{abstract}

\section{Introduction}

Intensive care units (ICUs) produce continuous, high-frequency streams of
physiological measurements that clinicians must integrate, under time pressure,
into decisions with life-or-death consequences. Predicting adverse outcomes such
as in-hospital mortality or the early onset of sepsis from these streams is of
direct clinical value \citep{rajkomar2018scalable, komorowski2018artificial,
moor2021early, sendak2020human}, and a series of public ICU benchmarks has
standardized its study \citep{silva2012predicting,
PhysioNet-challenge-2019-1.0.0, johnson2016mimic, harutyunyan2019multitask}.
Because deterioration usually manifests as a diffuse pattern across many
weakly informative variables and time points, a risk score is actionable only if
clinicians can identify \emph{which} observations drive it and in \emph{which
direction}.

Modeling these signals is challenging for two reasons. Clinical time series are
\emph{irregularly sampled}, variables are measured at different,
condition-dependent rates, so the data do not form a regular tensor. They are
also \emph{missing-not-at-random}, an absent laboratory value is not a normal
one, and the decision to measure carries information. GRU-D first showed that
modeling elapsed time and informative missingness explicitly is essential
\citep{che2018recurrent}, and much subsequent work has treated irregularity as
a first-class modeling target \citep{cao2018brits, shukla2019interpolation,
shukla2021multi, rubanova2019latent, sun2026review}.

Transparency is an equally important requirement. Predictions in high-stakes
clinical settings must be inspectable and challengeable, and several authors
have argued that such decisions should favor models that are interpretable by
design rather than relying on post-hoc explanations \citep{rudin2019stop,
caruana2015intelligible}. Clinicians need explanations they can act on \citep{tonekaboni2019clinicians}. We ask for one that
is \emph{signed} (which direction an observation pushes the risk),
\emph{deterministic} (free of sampling and discretization variance), and \emph{inexpensive} enough for
bedside use; few existing methods satisfy all
three.

Existing approaches address only subsets of these requirements. Attention-based
interpretable models are inexpensive, but the attention weights themselves are
non-negative and carry no direction \citep{guo2019exploring}, and their
faithfulness is debated \citep{jain2019attention, wiegreffe2019attention};
RETAIN obtains signed contributions by keeping its prediction linear in the
input embeddings \citep{choi2016retain}, at a cost in capacity
(Table~\ref{tab:performance}). Post-hoc methods are signed, but Integrated
Gradients and SHAP need many forward passes for path integration or sampling
\citep{sundararajan2017axiomatic, lundberg2017unified}, DeepLIFT is single-pass
yet relies on a reference input \citep{shrikumar2017learning}, and such attributions can be
fragile to perturbations and to the evaluation protocol
\citep{ghorbani2019interpretation, adebayo2018sanity, hooker2019benchmark}. Interpretable-by-construction networks such as SENN and
B-cos \citep{alvarez2018towards, 9879849} are signed and inexpensive, but
their linear coefficients are input-dependent outputs of the network itself,
and neither addresses irregular sampling (Appendix~\ref{sec:rw_interp}).

We present TRACE (Temporal Relevance Attribution for Clinical Explanations), a
clinical time-series framework co-designed for prediction and attribution. The
design principle is deliberately minimal. Identify the few mechanisms that make
exact credit assignment ill-posed, and replace only those. TRACE therefore keeps
a high-capacity front end for irregular multivariate data (decay-aware
imputation, per-variable encoding, and a learnable inter-variable graph) and
replaces only the temporal core with a softmax-free retentive encoder
\citep{sun2023retentive}, whose input-independent causal weighting makes the
contribution of any past state to a future output a single closed-form
coefficient (Section~\ref{sec:attribution}). For any fixed input, TRACE thus reduces
to an affine map whose logit decomposes exactly into signed per-variable,
per-timestep contributions in a single backward pass. To our knowledge, TRACE is the first model for irregular clinical time series that offers an attribution that is signed, single-pass and exact at this level of predictive power.

Our contributions are threefold:
\begin{itemize}[leftmargin=*]
    \item \textbf{First exact attribution at top accuracy.} We need one backward pass to decompose each prediction logit exactly into signed per-variable, per-timestep contributions, with a completeness gap at round-off (Table~\ref{tab:fidelity_efficiency}). We achieve it without sacrificing predictive power. TRACE has the best AUROC and AUPRC among interpretable models and the highest AUPRC of all baselines on three ICU benchmarks (Table~\ref{tab:performance}).
    \item \textbf{An architecture built for exactness.} We design the architecture so that the decomposition is exact by construction rather than by a post-hoc rule. Softmax-free retention mixes time steps without a pointwise nonlinearity, which makes its temporal coefficients reference-free and unique (Proposition~\ref{prop:uniqueness}). We verify the design on trained models. Gradient$\times$Input and Integrated Gradients leave a completeness gap on the same checkpoints (Table~\ref{tab:fidelity_efficiency}), and an exact frozen-gate decomposition of a GRU changes with the linearization rule, whereas TRACE's ranking does not (Appendix~\ref{app:why-retnet}).
    \item \textbf{A validated faithfulness test.} We show that the single-budget test of prior work fails. At a 50\% budget, its Top-50 arm cannot separate rankings and its Bottom-50 arm drives variables extinct. To better evaluate attribution rankings, we propose graded ROAR (gROAR), which scores every ranking against a random mask at each budget. We further validate the test with a mask-preserving control and with perturbation tests without retraining (Section~\ref{sec:interpretability}, Appendices~\ref{app:groar_tables} and~\ref{app:perturbation}).
\end{itemize}

\section{Related Work}
\label{sec:related}
We summarize the four threads TRACE builds on; a fuller discussion of each is
given in Appendix~\ref{app:related}.

\textbf{Irregular clinical time series.}
GRU-D established that elapsed-time decay and missingness masks are essential
for ICU prediction \citep{che2018recurrent}; later work pursued learned
imputation \citep{cao2018brits}, interpolation and multi-time attention
\citep{shukla2019interpolation, shukla2021multi}, and continuous-time dynamics
\citep{rubanova2019latent, kidger2020neural}. TRACE adopts GRU-D's decay-aware
imputation but factors it out as a standalone input-linear step whose
coefficients depend only on elapsed time, so that for a fixed observation
pattern the map from observed to imputed inputs is linear and does not entangle
the attribution path.

\textbf{Relational and Transformer models.}
Graph-based models learn dependencies among physiological variables
\citep{zhang2021graph, piao2025garnn}; GARLIC \citep{wang2026garlic} combines
graph message passing with sequential attention, but its explanations are
unsigned attention weights. Transformers adapted to time series
\citep{nie2022time, liu2024itransformer} require an
imputation or binning front-end for irregular data; we equip our transformer baselines with the same
decay imputation for a paired comparison. TRACE keeps GARLIC's relational
front-end and replaces only its temporal core.

\textbf{Interpretability of clinical sequence models.}
Intrinsically interpretable predictors expose attention-style importances
\citep{choi2016retain, guo2019exploring} whose faithfulness remains debated
\citep{jain2019attention, wiegreffe2019attention}. Post-hoc methods such as Integrated Gradients and SHAP \citep{sundararajan2017axiomatic,
lundberg2017unified} and sequence-specific explainers
\citep{NEURIPS2020_08fa4358, pmlr-v139-crabbe21a, 10.1145/3447548.3467166}
rely on path integration, perturbation, or sampling, whose cost grows with
sequence length, whereas DeepLIFT \citep{shrikumar2017learning} is single-pass
but relies on a reference input, and FullGrad \citep{srinivas2019full, wang2024gradient} establishes a complete decomposition for ReLU networks, a class that excludes attention and gated models; their rankings can be fragile and
protocol-dependent \citep{ghorbani2019interpretation, adebayo2018sanity,
hooker2019benchmark}; attention-LRP rules
\citep{chefer2021transformer} conserve relevance once
attention is frozen \citep{pmlr-v162-ali22a}. Interpretable-by-construction networks such as SENN and
B-cos \citep{alvarez2018towards, 9879849} obtain a local linear summary through
input-dependent coefficients; TRACE instead fixes its temporal coefficients by
architecture and confines the remaining input dependence to attention scores
frozen at evaluation, so that the temporal coefficients are closed-form and
need no reference point (Proposition~\ref{prop:uniqueness}).

\textbf{Linear state-space and retentive models.}
S4, Mamba, and RetNet \citep{gu2021efficiently, gu2023mamba, sun2023retentive}
replace gated recurrence with structured linear mixing. S4 uses
input-independent temporal coefficients and RetNet an input-independent causal decay, whereas Mamba's selectivity
re-introduces input-dependent transition matrices, so that even when frozen
the temporal coefficients are products of $t-j$ input-dependent factors rather than
a single closed-form scalar. TRACE therefore adopts RetNet's input-independent causal
weighting; to our knowledge this interpretability property of the RetNet family
has not been exploited. More broadly, the co-design principle is to diagnose
which mechanisms make exact credit assignment ill-posed (here, the gated nonlinear recurrence along time) and to replace
only those; the diagnosis is not specific to retention or to healthcare.

\section{Methods}
\label{sec:method}
\subsection{Problem Setup and Notation}
We consider binary outcome prediction, such as in-hospital mortality or early
sepsis, from irregularly sampled, multivariate ICU time series. For each patient,
we observe a time series $X\in\mathbb{R}^{K\times T}$ over $K$ clinical variables
and $T$ (binned) time steps, together with a binary observation mask
$M\in\{0,1\}^{K\times T}$, where $m_{k,t}=1$ if variable $k$ is observed at time
$t$, the corresponding observation timestamps, and a binary outcome label
$y\in\{0,1\}$. Our objectives are twofold: (i) estimate the outcome probability
$\hat{y}=\sigma(\hat{z})=\Pr(y=1\mid X,M)$ through a scalar logit $\hat{z}$, and
(ii) produce an attribution matrix $C\in\mathbb{R}^{K\times T}$ that
\emph{exactly} reconstructs the logit,
$\hat{z}=\sum_{k,t}C_{k,t}+b_{\text{global}}$, where each $C_{k,t}$ is the signed contribution
of variable $k$ at time $t$ (Appendix~\ref{app:backward_pass}). Throughout,
we use $D$ to denote the per-variable embedding dimension, $H$ the temporal
hidden dimension, $W$ the sliding-window length, and $L$ the number of retention
layers.

\subsection{TRACE Architecture}

\begin{figure*}[t]
\centering
\includegraphics[width=\textwidth]{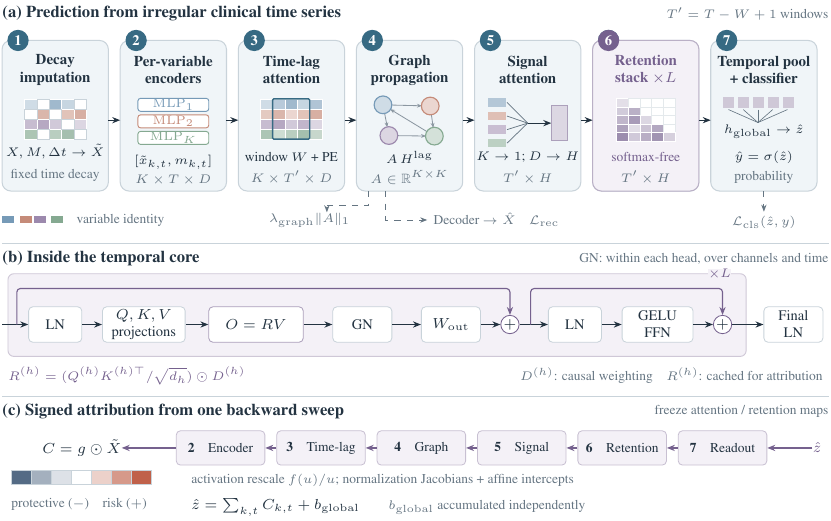}
\caption{TRACE prediction and attribution.
(a)~Seven stages map irregular inputs, observation masks, and elapsed times to
the logit $\hat z$ and probability $\hat y$. Colored rows identify variables;
the dashed decoder branch supplies reconstruction supervision outside the
prediction path. Time-lag, signal, and temporal attention retain softmax.
(b)~Each retention block contains pre-LayerNorm, multi-head softmax-free
mixing, GroupNorm, an output projection, and a residual GELU FFN; a final
LayerNorm follows the $L$ blocks; $D^{(h)}$ is the input-independent causal
weighting (Appendix~\ref{app:forward_pass}).
(c)~With attention and retention maps cached, one reverse sweep through
stages~7--2 ends at the imputed input $\tilde X$, yielding signed contributions
$C=g\odot\tilde X$, which are then passed on to the measurements (Section~\ref{sec:attribution}). The independently accumulated affine terms complete
$\hat z=\sum_{k,t}C_{k,t}+b_{\mathrm{global}}$.}
\label{fig:architecture}
\end{figure*}

TRACE retains the strong irregular time-series feature extractor of recent graph-attention
ICU models while replacing the component that prevents a unique exact attribution.
Figure~\ref{fig:architecture} provides an overview of the architecture; full equations are in
Appendix~\ref{app:forward_pass}. The architecture comprises seven stages: 
(1)~input-linear decay imputation;
(2)~per-variable encoders;
(3)~per-variable time-lag attention for local temporal patterns;
(4)~linear graph message passing via a learnable adjacency matrix $A\!\in\!\mathbb{R}^{K\times K}$;
(5)~cross-variable signal attention that fuses $K$ channels into one vector per position;
(6)~stacked multi-head softmax-free retention layers with input-independent
causal weighting, GroupNorm, and residual FFN;
(7)~temporal attention pooling followed by a classifier.

TRACE is intentionally modular. The decay imputation follows GRU-D's
input-decay principle \citep{che2018recurrent}, factored into a standalone
input-linear step (Appendix~\ref{sec:rw_irregular}); the learnable variable
graph follows Raindrop \citep{zhang2021graph}; and the relational front end as
a whole (stages~1--5) is inherited from GARLIC \citep{wang2026garlic}.
TRACE departs from GARLIC at the temporal core. The GRU is replaced by
stacked \emph{softmax-free} retention adapted from RetNet
\citep{sun2023retentive} (stage~6), with GroupNorm taking over the stabilizing
role of the softmax. Section~\ref{sec:attribution} explains why this single
replacement is what makes the temporal part of the exact attribution unique. Empirically it costs no
accuracy: TRACE exceeds GARLIC on all six dataset$\times$metric cells (Table~\ref{tab:performance}) while upgrading its attention-weight
explanations to an exact, signed decomposition of the logit.

\subsection{Exact Attribution Via One-Pass Decomposition}
\label{sec:attribution}

For every prediction we seek signed, logit-scale contributions $C_{k,t}$ for each
variable $k$ and time $t$ satisfying
\begin{equation}
\label{eq:completeness}
  \hat{z} \;=\; \sum_{k,t} C_{k,t} \;+\; b_{\text{global}}.
\end{equation}
Here, $b_{\text{global}}$ collects the network's additive constants (layer
biases, positional encodings, mask-path terms, and normalization intercepts), and the whole decomposition is computed in a
single backward pass.

Once a forward pass is complete, all intermediate activations and dynamic
coefficients, including attention weights and retention maps, are fixed at
their operating-point values. The linearization tools themselves are classical \citep{shrikumar2017learning, srinivas2019full}; what is new is the architectural choice that makes them compose to an exact decomposition end-to-end with reference-free temporal coefficients, and the falsifiable protocol that verifies it. We construct an equivalent local linear representation of the network by
treating each attention or retention map as a fixed linear operator and
replacing each elementwise nonlinearity $f$ by its effective slope
\citep{shrikumar2017learning, ancona2017towards},
\begin{equation}
\label{eq:rescale}
  S_{\text{eff}}(z) \;=\; f(z)/z ,
  \qquad\text{so that}\quad f(z) \;=\; S_{\text{eff}}(z)\,z
  \quad\text{\emph{exactly} at the operating point}.
\end{equation}
Unlike the ordinary derivative, which defines only a tangent approximation, this representation reproduces the activation exactly at the operating point. The primary obstacle in standard sequence
models is the \emph{temporal mixing}. Consider a GRU, which updates its state as
$h_t=(1-z_t)\odot h_{t-1}+z_t\odot\tanh(a_t)$. Even with the gates frozen, a measurement at step $j$ reaches step $t$ through a product of $t-j+1$ factors, each containing a $\tanh$. Each of them has to be linearized, and the result depends on the reference point chosen for that linearization. A GRU can therefore be decomposed completely, but not uniquely (Proposition~\ref{prop:uniqueness}, Appendix~\ref{app:why-retnet}).

TRACE constructs its temporal core so that the backward computation is a sequence of fixed linear operations. Throughout, $g$ with a subscript denotes the effective gradient of the logit $\hat{z}$ with respect to the intermediate quantity indicated by the subscript. Retention mixes time steps as
$o^{(h)}_t=\sum_{j\le t} R^{(h)}_{t,j}\,V^{(h)}_j$, in which $R^{(h)}_{t,j}$ is
the retention coefficient from time step $j$ to time step $t$ and $V^{(h)}_j$ is
the value representation of time step $j$ for head $h$
(Appendix~\ref{app:forward_pass}). Once the retention coefficients have been evaluated, the corresponding backward
operation is a single matrix transpose:
\begin{equation}
\label{eq:retention-backward}
  g_{V^{(h)}} \;=\; \big(R^{(h)}\big)^{\!\top} g_{o^{(h)}}.
\end{equation}
Because the causal weighting
$D^{(h)}$ is input-independent and no gate multiplies the value stream, the
coefficient of step $j$ is a single closed-form scalar.
The graph operator is likewise linear, and its backward operation is the transposed adjacency (Appendix~\ref{app:forward_pass}). Chaining these frozen operators from the classifier back
to the imputed input (stages 7$\,\to\,$2) yields the effective gradients
$g_{k,t}$ and the signed contributions $C_{k,t}=g_{k,t}\,\tilde{x}_{k,t}$ (positive =
risk-increasing, negative = protective) at a computational cost of the same
order as a forward evaluation (Appendix~\ref{app:time_complexity}). The imputation step is linear for a fixed observation pattern, so the same sweep passes through it and assigns the credit of every imputed entry to the measurements it was computed from. Each variable's total credit and the completeness identity stay unchanged. All experiments report this measurement-level credit. The full per-layer derivation is in
Appendix~\ref{app:backward_pass}.

TRACE does \emph{not} remove every nonlinearity. The three attention blocks
(time-lag, signal, temporal) keep their softmax; at attribution time their
weights are treated as constants and only the value path is attributed, as in
conservative attention propagation \citep{pmlr-v162-ali22a}; \emph{why} the attention weights take their
values is not itself attributed. Perturbation tests on the trained model show that the value path carries the decision (Appendix~\ref{app:perturbation}). What TRACE
removes is the obstruction in the temporal core. The retention mixing has no pointwise nonlinearity between time steps. The contribution of step $j$ to step $t$ is the single scalar $R_{t,j}$, so no reference has to be chosen for it. The rescale identity of Eq.~\eqref{eq:rescale} is needed only for the pointwise activations inside each layer. For a fixed input the network is therefore an affine function of $\tilde{X}$. The decomposition is exact, and its temporal coefficients are unique (Proposition~\ref{prop:uniqueness}).

Completeness is tested as a \emph{falsifiable} identity: the constant
$b_{\text{global}}$ is accumulated independently by propagating every additive
term of the frozen network (layer biases, positional encodings, normalization
intercepts) through the same frozen operators, so a bug in any single operator
produces a visible gap between the two sides of
Eq.~\eqref{eq:completeness}. An approximation that drops part of the computation
would likewise manifest as a nonzero completeness gap between the two sides of
the equation (Appendix~\ref{app:backward_pass}).
In practice, on held-out test samples TRACE yields a relative completeness gap at
single-precision round-off ($10^{-5}$ on P12 and $10^{-6}$ on P19,
Table~\ref{tab:fidelity_efficiency}) that falls below $10^{-13}$ when the same
computation is run in double precision, i.e., within machine precision: the
residual scales with machine epsilon, not with any approximation term,
confirming that the decomposition is numerically exact. An approximation term,
such as the Riemann discretization error of Integrated Gradients, is
precision-independent and would remain at its ${\sim}10^{-2}$ level in double
precision.

\subsection{Training Procedure}
TRACE is trained with a three-term objective
\begin{equation}
\label{eq:loss}
    \mathcal{L} \;=\; \lambda_{\text{cls}}\,\mathcal{L}_{\text{cls}}
    \;+\; \mathcal{L}_{\text{rec}}
    \;+\; \lambda_{\text{graph}}\,\lVert A\rVert_1 ,
\end{equation}
where $\mathcal{L}_{\text{cls}}$ is the binary cross-entropy on the outcome
label, $\mathcal{L}_{\text{rec}}$ is the masked reconstruction MSE from the
message-passing branch (its weight fixed to $1$), and the $\ell_1$ penalty on
the learnable adjacency $A$ encourages a sparse, interpretable variable
graph. The reconstruction/graph and classification pathways are optimized by an
alternating optimization schedule with separate Adam parameter groups; the
warm-up and early-stopping schedule are detailed in
Appendix~\ref{app:training}. 
\section{Experiments}
\subsection{Setup}
We evaluate on three public ICU benchmarks: PhysioNet-2012 (P12, in-hospital
mortality) \citep{silva2012predicting}, PhysioNet-2019 (P19, sepsis)
\citep{PhysioNet-challenge-2019-1.0.0}, and MIMIC-III (ICU cohort, in-hospital
mortality) \citep{johnson2016mimic}. The data are
divided once into a stratified 80/10/10 train/validation/test split that is
fixed and shared across every method; only the training seed varies, and each
model is trained with five different seeds (Appendix~\ref{app:training}).
We compare against nine baseline
models spanning several families: models for irregular series (GRU-D
\citep{che2018recurrent}, Raindrop \citep{zhang2021graph}, mTAND
\citep{shukla2021multi}, and MTSFormer \citep{zheng2024irregularity}), regular-series transformers with a decay
front-end (PatchTST \citep{nie2022time} and iTransformer
\citep{liu2024itransformer}), and intrinsically interpretable models (IMV-LSTM
\citep{guo2019exploring}, RETAIN \citep{choi2016retain}, and GARLIC
\citep{wang2026garlic}). Reproduction details and selected
configurations are in Appendix~\ref{app:baselines}. We report
AUROC and AUPRC, given the strong positive-class
imbalance; all values are 5-seed mean $\pm$ sample standard deviation. Attribution timings are measured on a single NVIDIA RTX~5090 (Appendix~\ref{app:repro}).
\FloatBarrier
\subsection{Prediction}
\label{sec:prediction}

Table~\ref{tab:performance} demonstrates that TRACE achieves the strongest
predictive performance overall. We achieve the highest AUPRC on all three datasets and the highest AUROC on P19 and MIMIC-III, while being the \emph{only} model in the comparison that
combines this with an exact, complete attribution. Against the strongest interpretable baseline, TRACE improves AUPRC by 5.1 percentage points on P12, 1.2 points on P19, and 2.3 points on MIMIC-III. All models, baselines included, are tuned on the same split (Appendix~\ref{app:baselines}). Ablations and hyperparameter sensitivity are in Appendices~\ref{app:training} and~\ref{app:additional}.

\begin{table*}[!htbp]
\caption{Predictive performance on the three ICU benchmarks. Values are the mean \(\pm\) sample standard deviation over five random seeds. The best result in each column is shown in bold.}
\label{tab:performance}
\centering
\small
\setlength{\tabcolsep}{4pt}
\renewcommand{\arraystretch}{1.10}
\begin{tabular}{@{}lcccccc@{}}
\toprule
& \multicolumn{2}{c}{P12} & \multicolumn{2}{c}{P19} & \multicolumn{2}{c}{MIMIC-III} \\
\cmidrule(lr){2-3} \cmidrule(lr){4-5} \cmidrule(lr){6-7}
Models & AUROC & AUPRC & AUROC & AUPRC & AUROC & AUPRC \\
\midrule
GRU-D          & 86.36 $\pm$ 0.22 & 56.21 $\pm$ 0.57 & 89.46 $\pm$ 0.31 & 54.75 $\pm$ 1.16 & 90.09 $\pm$ 0.29 & 65.77 $\pm$ 0.50 \\
mTAND          & \textbf{87.33 $\pm$ 0.39} & 58.28 $\pm$ 1.62 & 83.97 $\pm$ 0.56 & 35.75 $\pm$ 1.26 & 90.03 $\pm$ 0.23 & 66.14 $\pm$ 0.66 \\
RAINDROP       & 83.43 $\pm$ 0.80 & 46.91 $\pm$ 2.95 & 88.05 $\pm$ 1.06 & 51.33 $\pm$ 2.33 & 89.12 $\pm$ 0.34 & 62.29 $\pm$ 1.24 \\
MTSFormer      & 85.80 $\pm$ 0.24 & 56.44 $\pm$ 0.79 & 90.37 $\pm$ 0.63 & 57.12 $\pm$ 1.74 & 90.15 $\pm$ 0.29 & 64.02 $\pm$ 1.41 \\
\midrule
PatchTST       & 86.24 $\pm$ 0.48 & 56.63 $\pm$ 1.89 & 86.93 $\pm$ 0.49 & 47.01 $\pm$ 1.60 & 89.82 $\pm$ 0.32 & 65.80 $\pm$ 0.53 \\
iTransformer   & 86.60 $\pm$ 0.38 & 57.21 $\pm$ 1.35 & 87.60 $\pm$ 0.43 & 50.32 $\pm$ 1.43 & 90.33 $\pm$ 0.13 & 67.41 $\pm$ 0.41 \\
\midrule
IMV-LSTM       & 80.21 $\pm$ 1.24 & 43.58 $\pm$ 2.43 & 88.20 $\pm$ 0.83 & 48.34 $\pm$ 1.11 & 86.81 $\pm$ 1.31 & 58.11 $\pm$ 2.52 \\
RETAIN         & 83.45 $\pm$ 1.28 & 48.40 $\pm$ 2.21 & 86.23 $\pm$ 0.74 & 45.45 $\pm$ 1.91 & 88.90 $\pm$ 0.43 & 62.67 $\pm$ 1.16 \\
GARLIC         & 84.87 $\pm$ 1.01 & 53.82 $\pm$ 3.26 & 91.34 $\pm$ 0.36 & 57.73 $\pm$ 1.59 & 90.30 $\pm$ 0.74 & 65.74 $\pm$ 1.52 \\

\midrule
\textbf{TRACE (Ours)} & 86.83 $\pm$ 0.90 & \textbf{58.87 $\pm$ 1.97} & \textbf{91.54 $\pm$ 0.47} & \textbf{58.93 $\pm$ 2.64} & \textbf{91.02 $\pm$ 0.22} & \textbf{68.08 $\pm$ 0.55} \\

\bottomrule
\end{tabular}
\end{table*}

\subsection{Attribution Fidelity and Efficiency}
\label{sec:ig_vs_ours}
We compare against Gradient$\times$Input \citep{shrikumar2017learning, ancona2017towards} and
Integrated Gradients \citep{sundararajan2017axiomatic} (IG, $n{=}50$ steps).  IG is a standard post-hoc method with a completeness guarantee in the continuous-path limit
\citep{sundararajan2017axiomatic}.
We omit SHAP: kernel-based SHAP is computationally intractable for inputs of
dimensionality $K{\times}T$ in our test. The comparison thus spans
the practical spectrum from fast-but-unfaithful to slow-but-faithful.
We measure the relative completeness gap:
$\text{gap}_{\text{rel}} = \lvert\hat{z} - (\sum_{k,t} C_{k,t} + b_{\text{global}})\rvert
\,/\, \lvert\hat{z}\rvert$. For Gradient$\times$Input and IG, which have no bias term, the target is the logit difference to their baseline.
In Table~\ref{tab:fidelity_efficiency}, Gradient$\times$Input leaves a relative gap above $300\%$, reflecting its lack of any completeness guarantee; IG reduces this to $2$--$6\%$ but requires $50$ forward--backward passes; TRACE's exact decomposition leaves only floating-point round-off (measured with the independently accumulated bias of Section~\ref{sec:attribution}) in a single backward pass, running
$49$--$78\times$ faster than IG.

\begin{table}[!t]
\centering\small
\caption{Faithfulness (relative completeness gap, lower is better) and efficiency
(ms per test sample; speedup vs.\ IG $n{=}50$) on the same TRACE checkpoint.
Cross-seed mean over 5 seeds.}
\label{tab:fidelity_efficiency}
\begin{tabular}{llccc}
\toprule
Dataset & Method & gap$_{\text{rel}}\downarrow$ & ms/sample$\downarrow$ & speedup \\
\midrule
P12 & Gradient$\times$Input       & $3.20$ & $1.63$ & $38\times$ \\
P12 & IG ($n{=}50$)           & $6.4\times10^{-2}$ & $61.8$ & $1\times$ \\
P12 & \textbf{TRACE (exact)} & $\mathbf{1.0\times10^{-5}}$ & $\mathbf{0.79}$ & $\mathbf{78\times}$ \\
\midrule
P19 & Gradient$\times$Input      & $6.27$ & $1.18$ & $38\times$ \\
P19 & IG ($n{=}50$)           & $2.5\times10^{-2}$ & $44.5$ & $1\times$ \\
P19 & \textbf{TRACE (exact)} & $\mathbf{1.2\times10^{-6}}$ & $\mathbf{0.91}$ & $\mathbf{49\times}$ \\
\bottomrule
\end{tabular}
\end{table}

\subsection{Attribution Faithfulness: Comparison with Intrinsic Baselines}
\label{sec:interpretability}

\begin{figure}[!b]
\centering
\includegraphics[width=0.95\linewidth]{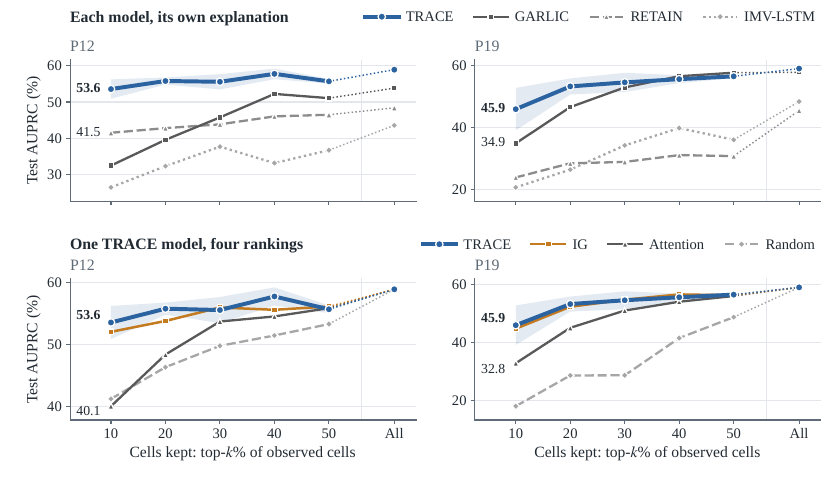}
\caption{gROAR sweeps on P12 and P19. We report the test AUPRC over five seeds after retraining on the top-$k$\% of observed cells.}
\label{fig:groar}
\end{figure}

We assess attribution faithfulness with \emph{graded ROAR} (gROAR), which applies the remove-and-retrain protocol of
\citet{hooker2019benchmark} to the observed cells of irregular series: inputs are ranked by attribution magnitude, the top $k$\% are retained, a \emph{fresh model is retrained} on the masked data, and we measure
the performance retained.\footnote{\citet{hooker2019benchmark} call the removal variant ROAR and the
retention variant KAR; gROAR uses retention (Appendix~\ref{app:perturbation}
explains why) and keeps the ROAR name for the retrain-based family.} Rather than judging a single retention budget, as prior interpretable-ICU work does \citep{wang2026garlic}, gROAR
sweeps $k\in\{10,20,30,40,50\}$ and evaluates the sweep with two tests, Page's $L$
for a monotone degradation trend and TOST for Top-50/Full equivalence. We compare against the other intrinsically
interpretable models (IMV-LSTM, RETAIN, GARLIC), each using its own native
importance. The retraining sweeps are run on P12 and P19; every cell retrains a
model from scratch, over $200$ runs per dataset across models, budgets,
rankings, and seeds. This is computationally prohibitive on MIMIC-III's
$103$-variable, $T{=}200$ grid, so MIMIC-III is evaluated on prediction
(Table~\ref{tab:performance}) only. We use the full sweep rather than the prior single-point
Top-/Bottom-$50\%$ protocol, which is confounded by variable extinction (Appendix~\ref{app:perturbation}).
Figure~\ref{fig:groar} (top; Table~\ref{tab:interpretability}, Appendix~\ref{app:groar_tables}) shows that TRACE's exact decomposition degrades the
most gracefully: at the $10\%$ budget its AUROC/AUPRC are $7\%$/$29\%$ higher than the next-best method on P12 and $5\%$/$31\%$ higher on P19. Page's $L$ test confirms a significant monotone trend for all methods. On P12 TRACE retains AUROC $85.76$ / AUPRC $53.55$ at a $10\%$ budget and its Top-$50\%$ model is statistically equivalent to the full model by a paired TOST \citep{schuirmann1987comparison}. On P19 it leads every baseline at the $10\%$ and $20\%$ budgets. TRACE is also the only model whose ranking beats a random mask of equal size at every budget (Table~\ref{tab:topk-attn}), which exposes a failure of existing attributions. TRACE's margin over random holds with the observation mask fixed and without retraining (Appendices~\ref{app:groar_tables} and~\ref{app:perturbation}). Here each model is explained by its own method, so a difference may come from the model as well as from the explanation. Section~\ref{sec:same_model_attr} removes this factor by comparing explanations on the same TRACE checkpoint.

\begin{figure}[!bp]
\centering
\includegraphics[width=0.91\linewidth]{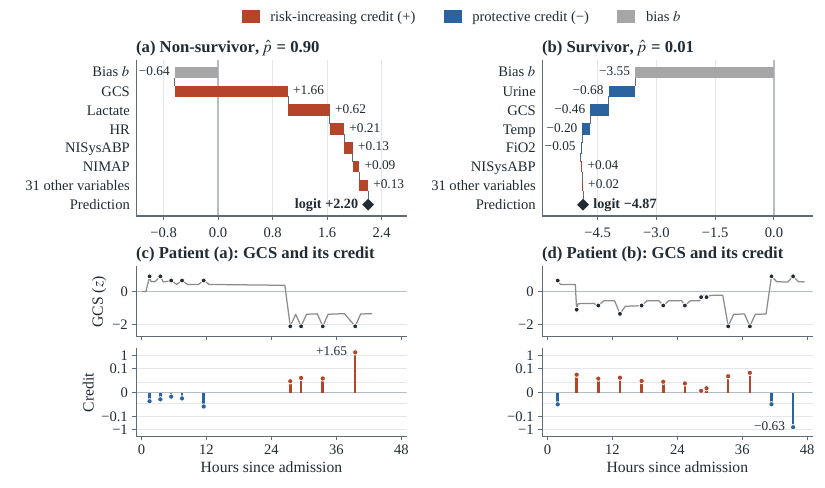}
\caption{Exact attribution on two P12 patients. (a,\,b)~The logit is the bias plus the signed credit of each variable. (c,\,d)~Glasgow Coma Scale (GCS) measurements and the credit of each measurement.}
\label{fig:case_study}
\end{figure}

\subsection{Same-Model Attribution Comparison}
\label{sec:same_model_attr}

To isolate attribution quality from model quality, we run four attribution
strategies on the \emph{same} TRACE checkpoint and compare under the gROAR
protocol: random, GARLIC-style attention-based attribution computed from TRACE's own attention weights, TRACE's exact attribution, and IG
($n{=}32$; the sweep's cost is dominated by retraining, and IG here serves only
to rank inputs, so fewer steps suffice than in the faithfulness benchmark of
Section~\ref{sec:ig_vs_ours}). Figure~\ref{fig:groar} (bottom) summarizes the sweep; Table~\ref{tab:same_model_topk} in Appendix~\ref{app:groar_tables} reports it in full. Both
TRACE exact and IG outperform the random baseline at every budget and the attention-based ranking up to the $40\%$ budget. At the $10\%$ budget TRACE's AUROC/AUPRC are $14\%$/$34\%$ higher than the attention-based ranking on P12 and $8\%$/$40\%$ higher on P19. TRACE's attribution matches or exceeds IG in AUROC on P19 at every budget and is within seed noise of IG elsewhere, while being 49--78$\times$ faster
(Table~\ref{tab:fidelity_efficiency}). The attention-based method performs at or
below random at low retention on P12, consistent with findings that attention
weights are unreliable importance indicators \citep{jain2019attention}.

\subsection{Case Study}
\label{sec:case_study}

Figure~\ref{fig:case_study} shows what an exact attribution looks like for two P12 patients. The predicted logit equals the bias plus one signed credit per variable, so the explanation can be read like an account. For the non-survivor (a), the logit of $+2.20$ ($\hat p=0.90$) comes mostly from the Glasgow Coma Scale (GCS, $+1.66$) and lactate ($+0.62$), which reflect neurological state and perfusion. For the survivor (b), urine output, GCS and temperature lower the logit further from an already low baseline. Panels (c) and (d) look inside the GCS credit of each patient. A normal score lowers the risk and a depressed score raises it, and when the survivor's GCS recovers, its credit turns protective again. Attention weights are non-negative, so they can show neither the direction of an effect nor how the effects add up.

\section{Conclusion}
\label{sec:conclusion}

We presented TRACE, built on the principle of  \emph{architecture--attribution co-design}. The
architecture is chosen so that, for any fixed input, one backward pass
decomposes the logit exactly into signed per-variable, per-timestep
contributions. This exactness is achieved without compromising predictive accuracy. TRACE has the best AUROC and AUPRC among interpretable models and the highest AUPRC of all baselines on three ICU benchmarks, its completeness gap is at floating-point round-off, and its attribution runs 49--78$\times$ faster than Integrated Gradients. These guarantees arise directly from the architecture: Retention mixes time steps without a pointwise nonlinearity, so its temporal coefficients need no linearization rule, and the ranking stays the same under either linearization rule, unlike that of a gated recurrence. We also
introduced gROAR, a graded remove-and-retrain protocol that sweeps retention
budgets and tests the sweep for a monotone trend and for equivalence to the
full model. Under gROAR, TRACE is the only interpretable model whose ranking beats a random mask at every budget, and with only 10\% of the inputs kept it leads every interpretable baseline. TRACE's margin over random holds with the observation mask fixed and without retraining. On the same checkpoint, its exact attribution matches Integrated Gradients, while the attention-based ranking falls to random level on P12. Faithful
interpretability and strong prediction are therefore not mutually exclusive.

Some limitations remain. Attention weights are held fixed rather than
attributed, so the attribution explains the value path only. The current experiments consider binary outcomes over 48-hour ICU windows, and the computationally intensive gROAR sweeps are limited to P12 and P19. Moreover, the evaluation is retrospective and based on public benchmarks; it does not establish clinical utility or safety in prospective practice.

Three directions follow. First, the same model can be applied more widely:
multi-site cohorts, multi-class and continuous targets, and static covariates
brought into the decomposition. Second, the co-design principle can be tested
beyond this instance, by replacing retention with other sequence cores whose
dynamic coefficients are input-independent, such as structured state-space
models, and by moving to domains outside healthcare. Third, the clinical
setting itself can be taken further. Attribution can be updated incrementally
as new measurements arrive, and its effect on clinician decisions can be
measured in human-in-the-loop studies. This would help connect mathematical faithfulness to clinician understanding and decision quality.

\section*{Reproducibility Statement}
All datasets are public: PhysioNet-2012 and PhysioNet-2019 are freely
available, and MIMIC-III is available under a credentialed data-use agreement;
the stratified split (\code{random\_state}$=0$) and
seeds are fixed and shared across every method (Appendix~\ref{app:datasets}).
Architecture and training hyperparameters, including the selected
configurations for every baseline, are listed in Appendices~\ref{app:training}
and~\ref{app:baselines}. The full forward and backward derivations underlying
the exact decomposition are given in Appendix~\ref{app:full_derivation}, and the
independent-bias completeness check that validates them is released as a
standalone script together with the training and attribution code
(Appendix~\ref{app:repro}).

\bibliographystyle{plainnat}
\bibliography{refs}

\newpage
\appendix
\AddToHook{cmd/section/before}{\FloatBarrier\Needspace{6\baselineskip}}

{\Large Appendix}
\section{Full Derivation}
\label{app:full_derivation}

\subsection{Forward Pass}
\label{app:forward_pass}

\paragraph{Notation and backward convention.}
Throughout the backward pass, $g$ with a subscript denotes the gradient of the
scalar logit $\hat{z}$ with respect to the intermediate quantity indicated by
the subscript, written as a \emph{column vector} (one such vector per time step
and, where applicable, per variable). For a linear layer $y = Wx$ with $W$
stored in the standard implementation layout
$W\in\mathbb{R}^{\text{out}\times\text{in}}$, the gradient therefore
back-propagates as $g_x = W^{\top} g_y$. For a mixing along the time or variable
axis, $O = RV$, the gradient of each value $v_j$ collects
$g_{v_j} = \sum_t R_{t,j}\, g_{o_t}$, i.e., $G_V = R^{\top} G_O$ when the
per-step gradients are stacked as rows. All transposes below follow these two
rules, and the derivation matches the reference implementation.

\textbf{Input Decay Imputation:}
Clinical time series in the ICU are inherently irregularly sampled and
characterized by pervasive missing values. Naive imputation strategies (e.g.\
static zero-filling or pure forward-filling) often distort the underlying
physiological dynamics. While GRU-D \citep{che2018recurrent} pioneered decay-based
modeling of informative missingness, it applies elapsed-time decay both to the
input and to the hidden state inside the gated recurrent transition. The decay
rates themselves depend only on elapsed time, but the hidden-state decay path
passes through the gates, so its effect on the prediction is not a closed-form
per-feature quantity. TRACE keeps only the input decay, as a standalone
pre-encoding step whose coefficients depend on the elapsed time and on
input-independent parameters. As a result the imputation is a \emph{linear}
operator on the input values (for a fixed observation pattern), which is what
keeps the attribution path closed-form and residual-free (Section~\ref{sec:attribution}).

Let $X \in \mathbb{R}^{K \times T}$ denote the multivariate input for a patient,
with $K$ clinical variables and $T$ time steps, and $M \in \{0,1\}^{K \times T}$
the binary observation mask ($m_{k,t}=1$ iff variable $k$ is observed at time
$t$). For missing entries we accumulate the elapsed time,
$\Delta t_{k,t}=(s_t-s_{t-1})+(1-m_{k,t})\,\Delta t_{k,t-1}$ with $s_t$ the time stamp of step $t$. As the gap grows, confidence in the last observed
value decays and the estimate reverts to the empirical mean $\bar{x}_k$. We model
this with a decay factor $\lambda_{k,t}\in(0,1]$ parameterized by
variable-specific learnable scalars $w_k,b_k$:
\begin{equation}
    \lambda_{k,t} = \exp\!\big( -\max(0,\, w_k\,\Delta t_{k,t} + b_k) \big).
\end{equation}
As in the official implementation of Latent ODE \citep{rubanova2019latent}, $\Delta t_{k,t}$ is divided by its largest value in the batch, the span of the observation window, a rescaling of the time unit.
Crucially $\lambda_{k,t}$ does \emph{not} depend on the input values $x$; it is a
fixed coefficient once $\Delta t$ and the mask are given. The imputed value is the
convex combination
\begin{equation}
    \tilde{x}_{k,t} = m_{k,t}\,x_{k,t}
      + (1-m_{k,t})\big[\lambda_{k,t}\,x^{(\text{last})}_{k,t}
      + (1-\lambda_{k,t})\,\bar{x}_k\big].
\end{equation}
Both $x^{(\text{last})}_{k,t}$ (a forward-fill) and $\bar{x}_k$ (a temporal mean)
are linear in $X$, and $\lambda_{k,t}$ is input-independent; hence
$X\mapsto\tilde{X}$ is a linear map. The
completed tensor $\tilde{X}\in\mathbb{R}^{K\times T}$ is passed downstream. Because the map is linear, the attribution computed on $\tilde{X}$ is passed on exactly to the measurements (Appendix~\ref{app:backward_pass}).

\textbf{Variable-Wise Feature Encoding:}
Each variable $k$ is processed by its own 2-layer MLP, keeping the initial feature
extraction strictly decoupled across variables. For each $(k,t)$ we
form the 2-vector $[\tilde{x}_{k,t},\, m_{k,t}]$ and compute
\begin{equation}
    e_{k,t} = W_2^{(k)}\,\sigma_{\mathrm{ReLU}}\!\Big( W_1^{(k)}
      \begin{bmatrix} \tilde{x}_{k,t} \\ m_{k,t} \end{bmatrix} + b_1^{(k)} \Big)
      + b_2^{(k)},
\end{equation}
with $\sigma_{\mathrm{ReLU}}$ the ReLU activation (we reserve plain $\sigma$ for the logistic sigmoid; $\sigma_{\mathrm{ReLU}}$ and the GroupNorm scale $\sigma^{\mathrm{GN}}$ carry explicit marks), $W_1^{(k)}\in\mathbb{R}^{D\times 2}$,
$W_2^{(k)}\in\mathbb{R}^{D\times D}$ with $D$ denoting the hidden layer dimension and the parameters are not shared across variables. This yields
$E\in\mathbb{R}^{K\times T\times D}$; each $e_{k,t}$ depends only on variable $k$.

\textbf{Time-Lag Attention (intra-variable temporal alignment):}
We apply self-attention independently within each variable's sliding window of
size $W$. Windows are indexed by their starting time step
$\tau\in\{1,\dots,T'\}$, $T'=T-W+1$; from this stage on, the sequence axis
runs over windows rather than time steps. For window position
$w\in\{0,\dots,W-1\}$ we add a sinusoidal positional encoding,
$z^{(k)}_{\tau,w}=e_{k,\tau+w}+PE_w$. The resulting vectors are projected through variable-specific query, key, and value transformations $Q_k$, $K_k$, and $V_k$. For window $\tau$, the attention weights are
$\beta^{(k,\tau)}_{i,i'}=\mathrm{Softmax}_{i'}(Q_k(z^{(k)}_{\tau,i})\,K_k(z^{(k)}_{\tau,i'})^{\!\top}/\sqrt{D})$;
they are computed separately for every window and therefore depend on $\tau$. The
output for variable \(k\) and window \(\tau\) is:
\begin{equation}
    h^{\mathrm{lag}}_{k,\tau}
      = \sum_{i'=0}^{W-1}
        \bigg(\sum_{i=0}^{W-1}\beta^{(k,\tau)}_{i,i'}\bigg) V_k(z^{(k)}_{\tau,i'}),
\end{equation}
i.e.\ each value $V_k(z^{(k)}_{\tau,i'})$ is weighted by the total attention it
receives from all query positions, $\sum_i\beta^{(k,\tau)}_{i,i'}$. Collecting the window representations across variables and windows gives
\[
H^{\mathrm{lag}}
=
\left\{
h_{k,\tau}^{\mathrm{lag}}
\right\}_{k,\tau}
\in
\mathbb{R}^{K\times T'\times D}.
\]

\textbf{Inter-Variable Spatial Correlation:}
We model cross-variable dependencies with a learnable adjacency matrix
$A\in\mathbb{R}^{K\times K}$. At each window $\tau$, we apply
a single linear message-passing operation along the variable axis:
\begin{equation}
    H^{\mathrm{latent}}_{:,\tau,:}
    =
    A H^{\mathrm{lag}}_{:,\tau,:},
    \qquad
    \tau = 1,\ldots,T'.
    \label{eq:graph_message_passing}
\end{equation}
Equivalently, we write
$H^{\mathrm{latent}} = A H^{\mathrm{lag}}$, with the multiplication understood
to act on the variable dimension. The resulting tensor satisfies
$H^{\mathrm{latent}} \in \mathbb{R}^{K \times T' \times D}$.
We initialize \[
    A = I + 0.2\,\mathbf{1},
\] to emphasize self-loops
while allowing initial cross-talk. A separate 2-layer MLP branch (off the
prediction path) decodes each latent vector $h^{\mathrm{latent}}_{k,\tau}$ (the
entry of $H^{\mathrm{latent}}$ for variable $k$ and window $\tau$) into a
reconstruction $\hat{x}_{k,\tau}$ of the observed value at the last time step of
that window, $x_{k,\tau+W-1}$, which serves as a self-supervised regularizer:
\begin{equation}
  \begin{aligned}
    \hat{x}_{k,\tau} &= W_2^{mp}\,\sigma_{\mathrm{ReLU}}\!\big(W_1^{mp}\,h^{\mathrm{latent}}_{k,\tau}+b_1^{mp}\big)+b_2^{mp}, \\
    \mathcal{L}_{\text{rec}}
      &= \frac{\sum_{k,\tau} m_{k,\tau+W-1}\,\big(x_{k,\tau+W-1}-\hat{x}_{k,\tau}\big)^2}{\sum_{k,\tau} m_{k,\tau+W-1}} .
  \end{aligned}
\end{equation}
As in GARLIC's implementation, the code divides this error by the observation rate of the batch, a positive rescaling of $\mathcal{L}_{\text{rec}}$.
This reconstruction branch does not contribute to the prediction logit $\hat{z}$. Its ReLU therefore lies outside the attribution path. The predictive path uses only the linear graph operator $A$,
whose exact backward operation is $A^{\top}$.

\textbf{Signal Attention (cross-variable aggregation):}
Signal attention operates along the variable axis and compresses the \(K\) message-passed representations into a single vector.
Each token first receives a sinusoidal encoding of its variable index, omitted from the equations below.
For query variable $k$ and key/value variable $k'$, define
\begin{equation}
    \alpha_{k,k',\tau}
    =
    \operatorname{softmax}_{k'}
    \left(
        \frac{
            Q\!\left(h_{k,\tau}^{\mathrm{latent}}\right)
            K\!\left(h_{k',\tau}^{\mathrm{latent}}\right)^{\top}
        }{
            \sqrt{D}
        }
    \right).
    \label{eq:signal_attention_weights}
\end{equation}

The cross-variable representation is then
\begin{equation}
    v_{\mathrm{out},\tau}
    =
    \sum_{k=1}^{K}
    \sum_{k'=1}^{K}
    \alpha_{k,k',\tau}
    V\!\left(h_{k',\tau}^{\mathrm{latent}}\right).
    \label{eq:signal_attention}
\end{equation}
A linear projection $W_{\text{proj}}\in\mathbb{R}^{H\times D}$ then maps
$v_{\text{out},\tau}$ to the hidden width $H$, giving the fused state
$h_\tau = W_{\text{proj}}\, v_{\text{out},\tau}\in\mathbb{R}^H$. The sequence
$\{h_\tau\}_{\tau=1}^{T'}$ is the input to the temporal core; stages~6--7
operate on this length-$T'$ sequence, and we index its positions by
$t,j\in\{1,\dots,T'\}$ there (so $h_t\equiv h_\tau$ for $t=\tau$).

\textbf{Explainable Temporal Dynamics via Stacked Retention:}
Conventional recurrent units (GRU/LSTM, \citealp{che2018recurrent}) couple time steps through
\emph{input-dependent multiplicative gates} (e.g.\ $z_t\odot h_{t-1}$ with
$z_t=\sigma(\cdot)$): a frozen-gate linearization still exists, but every step adds a $\tanh$ whose
linearization depends on a reference point, so the decomposition is not unique
(Appendix~\ref{app:why-retnet}). TRACE instead adapts RetNet \citep{sun2023retentive}, whose temporal coupling is governed by an input-independent causal weighting. The temporal contribution is then a single closed-form
coefficient. For each of the $n_h$ retention heads $h$ we project $Q^{(h)},K^{(h)},V^{(h)}\in\mathbb{R}^{T'\times d_h}$, $d_h=H/n_h$,
and form a causal weighting matrix $D^{(h)}$ (superscripted to distinguish it
from the embedding width $D$) with $D^{(h)}_{t,j}=0$ for $j>t$.
RetNet's general form is $D^{(h)}_{t,j}=\gamma_h^{\,t-j}$ with a per-head rate
$\gamma_h\in(0,1]$; we learn $\gamma_h=\sigma(\theta_h)\in(0,1)$ for each head, and any
input-independent choice of $D^{(h)}$ leaves the derivation below unchanged. The retention coefficient is
\begin{equation}
    R^{(h)}_{t,j} = \Big(\tfrac{Q^{(h)}_t\,{K^{(h)}_j}^{\!\top}}{\sqrt{d_h}}\Big)\odot D^{(h)}_{t,j}.
\end{equation} The output is a direct linear combination of the value stream, weighted by retention coefficients cached at their forward-pass values:
\begin{equation}
    o^{(h)}_t = \sum_{j\le t} R^{(h)}_{t,j}\,V^{(h)}_j .
\label{eq:retention-forward}
\end{equation}
Each retention sub-layer applies a LayerNorm to its input, computes the
retention output above, applies Group Normalization within each head over its
channels and all $T'$ positions (which replaces the softmax for numerical
stability) and an output projection $W_{\text{out}}$,
and adds the residual; a residual FFN sub-layer with a GELU activation follows.
After the $L$ residual blocks, a final LayerNorm $\mathrm{LN}_f$ is applied to the
stack output $U=\{u_t\}_{t=1}^{T'}$. We denote its output by
$H_{\text{ret}}=\{h^{\mathrm{ret}}_t\}_{t=1}^{T'}\in\mathbb{R}^{T'\times H}$. Replacing recurrent
gates with this softmax-free linear causal mixing keeps long-range
temporal modeling and makes the temporal coefficients closed-form.

\textbf{Temporal Attention (global aggregation):}
A global Temporal Attention condenses the sequence
$H_{\text{ret}}\in\mathbb{R}^{T'\times H}$ into a single global representation. After adding temporal positional encodings, we construct query, key, and value representations and compute $\eta_{t,t'}=\mathrm{Softmax}_{t'}(Q_tK_{t'}^{\!\top}/\sqrt{H})$,
then sum over the query positions $t$:
\begin{equation}
    h_{\text{global}} = \sum_{t}\sum_{t'} \eta_{t,t'}\,V_{t'} , \qquad V_{t'} = W_v^{\mathrm{ta}}\,\tilde{h}_{t'} ,
\end{equation}
where $\tilde{h}_{t'}$ is the retention output at step $t'$ after positional encoding. During the backward pass $\eta$ is held at its evaluated value (a frozen
coefficient), so attribution propagates through the value path exactly.

\textbf{Classification Head:}
The classifier produces the scalar logit
\begin{equation}
    \hat{z} = W_2^{cls}\,\sigma_{\mathrm{ReLU}}\!\big(W_1^{cls}\,h_{\text{global}}+b_1^{cls}\big)+b_2^{cls},
\end{equation}
trained to minimize binary cross-entropy. The predicted probability is $\hat{y}=\sigma(\hat{z})$.

\textbf{Summary.}
Every operator above is either (i) linear, (ii) an elementwise activation
(ReLU, GELU) with an exact rescale multiplier, (iii) a normalization
with an exact Jacobian and affine intercept, or (iv) a dynamic coefficient
(attention or retention map) frozen at its evaluated value. The linear maps carry bias terms, omitted from the equations for brevity and accumulated in $b_{\text{global}}$. Consequently, for a
fixed input the map $\tilde{X}\mapsto\hat{z}$ is affine and reproduces $\hat z$
exactly, which is the starting point for the decomposition of
Appendix~\ref{app:backward_pass}.

\subsection{Backward Pass (Proof of Exactness)}
\label{app:backward_pass}

\textbf{Exact additive decomposition.}
Fix an input $X$ and cache every activation and dynamic weight at its evaluated
operating point. Each element-wise activation $f$ is replaced by its
\emph{rescale} multiplier (the DeepLIFT rule with a zero reference,
\citealp{shrikumar2017learning, ancona2017towards}), also known as the effective slope,
\begin{equation}
    S_{\text{eff}}(z) = \frac{f(z)}{z}, \qquad\text{so that } f(z)=S_{\text{eff}}(z)\,z,
\end{equation}
with the removable singularity at $z=0$ taken as the limit
($S_{\text{eff}}(0)=\tfrac12$ for GELU, $1$ for the identity, and
$\mathbf{1}[z>0]$ for ReLU, which coincides with its derivative). Unlike the raw
gradient, the rescale multiplier reproduces the activation exactly at the
operating point, including for non-homogeneous activations such as GELU. For attention and retention operations, we hold the coefficient-generating branches fixed at their evaluated values and propagate attribution through the corresponding value paths. The composition of these frozen maps is
affine, so there exist effective gradient coefficients $g_{k,t}$ and a constant
$b_{\text{global}}$ (absorbing all layer biases and positional-encoding
contributions) with
\begin{equation}
    \hat{z} = \sum_{k=1}^{K}\sum_{t=1}^{T} g_{k,t}\,\tilde{x}_{k,t} + b_{\text{global}} .
\end{equation}
We define the signed contribution of input \((k,t)\) as $C_{k,t}\coloneqq g_{k,t}\,\tilde{x}_{k,t}$,
so that $\hat{z}=\sum_{k,t}C_{k,t}+b_{\text{global}}$.
The coefficients $g_{k,t}$ are computed in two phases: (1) a forward pass caching all
pre-activations and dynamic weights; (2) a backward pass that propagates $g$
using the cached rescale multipliers and exact normalization Jacobians in place of
autograd derivatives. The constant $b_{\text{global}}$ is accumulated \emph{independently} during
the same backward sweep. Every additive constant of the frozen network (a
layer bias, a positional encoding, the mask-path term of the per-variable
encoder, or the affine intercept $f(x_0)-J_f\,x_0$ of a normalization
layer) is a fixed vector $c_s\in\mathbb{R}^{d_s}$ injected at some site $s$
of the computation graph. Because the frozen network is affine, the effect of
$c_s$ on the logit is the inner product of $c_s$ with the gradient of $\hat{z}$
with respect to the quantity at that site, $g_s\in\mathbb{R}^{d_s}$, which the
backward sweep has already computed when it reaches $s$. Hence
\begin{equation}
\label{eq:bglobal}
  b_{\text{global}} \;=\; \sum_{\text{sites } s} g_s^{\top} c_s .
\end{equation}
This choice is what makes Eq.~\eqref{eq:completeness} a testable identity.
The left-hand side $\hat{z}$ comes from an ordinary forward pass. The
right-hand side is assembled entirely from the backward sweep:
$\sum_{k,t}C_{k,t}$ uses the gradients $g_{k,t}$ at the input, and
$b_{\text{global}}$ uses the gradients $g_s$ at every bias site. If any
backward operator were implemented incorrectly, the gradients downstream of it
would be wrong in both terms, and the two sides would no longer agree. The
alternative of defining the constant as the residual
$b\coloneqq\hat{z}-\sum_{k,t}C_{k,t}$ would make the identity hold by
construction, whether or not the gradients are correct; it is convenient at
deployment but cannot detect an error. All reported completeness gaps use the
independent accumulation of Eq.~\eqref{eq:bglobal}.

\textbf{Classifier backward.}
Recall that the classification head is
\[
    \hat{z}
    =
    W_{2}^{\mathrm{cls}}
    \sigma_{\mathrm{ReLU}}\!\left(
        W_{1}^{\mathrm{cls}} h_{\mathrm{global}}
        +
        b_{1}^{\mathrm{cls}}
    \right)
    +
    b_{2}^{\mathrm{cls}}.
\]
With ReLU mask $M_{\text{ReLU}}=\mathbf{1}[W_1^{cls}h_{\text{global}}+b_1^{cls}>0]$, the gradient with respect to \(h_{\mathrm{global}}\) is
\begin{equation}
    g_{h_{\mathrm{global}}} = \big(W_1^{cls}\big)^{\!\top}\,\mathrm{diag}(M_{\text{ReLU}})\,\big(W_2^{cls}\big)^{\!\top}\ \in\mathbb{R}^{H}.
\end{equation}

\textbf{Temporal Attention backward.}
Holding $\eta$ fixed, the value at step $j$ receives the summed query attention
$\sum_{t}\eta_{t,j}$, so
\begin{equation}
    g_{h^{\mathrm{ret}}_j} = \Big(\sum_{t}\eta_{t,j}\Big)\,\big(W_v^{\mathrm{ta}}\big)^{\!\top} g_{h_{\mathrm{global}}},
\end{equation}
the gradient with respect to the $j$-th output of the retention stack (the
positional encoding is an additive constant and does not change the gradient).

\textbf{Final LayerNorm backward.}
The retention stack ends with the LayerNorm $\mathrm{LN}_f$ whose input is $u_j$
(Appendix~\ref{app:forward_pass}). With its exact Jacobian $J_{\mathrm{LN}_f}(u_j)$,
\begin{equation}
    g_{u_j} = J_{\mathrm{LN}_f}(u_j)^{\!\top}\, g_{h^{\mathrm{ret}}_j},
\end{equation}
and the affine intercept of $\mathrm{LN}_f$ is accumulated into $b_{\text{global}}$.

The stack of $L$ retention layers is then traversed from the last layer to the
first. Each layer consists of a retention sub-layer followed by an FFN
sub-layer; for each sub-layer we write $g_{\text{out}}$ and $g_{\text{in}}$ for
the gradients with respect to its output and its input. The traversal starts
from $g_{\text{out}} = g_{u_j}$ at the top and ends with
$g_{h_\tau}$, the gradient with respect to the fused state $h_\tau$ (position $j=\tau$).

\textbf{FFN sub-layer backward.}
For $x_{\text{out}}=x_{\text{ret}}+W_2^{\mathrm{ffn}}\,\mathrm{GELU}(W_1^{\mathrm{ffn}}\,\mathrm{LN}(x_{\text{ret}})+b_1^{\mathrm{ffn}})+b_2^{\mathrm{ffn}}$,
with GELU rescale $S_{\text{GELU}}$ and the exact LayerNorm Jacobian $J_{\text{LN}}$,
\begin{equation}
    g_{\text{in}} = g_{\text{out}}
      + J_{\text{LN}}^{\top}\,\big(W_1^{\mathrm{ffn}}\big)^{\!\top}\mathrm{diag}(S_{\text{GELU}})\,\big(W_2^{\mathrm{ffn}}\big)^{\!\top} g_{\text{out}} .
\end{equation}

\textbf{Retention sub-layer backward (temporal mixing).}
The sub-layer computes
$x_{\text{out}} = x_{\text{in}} + W_{\text{out}}\,\mathrm{GN}\big(\mathrm{Ret}(\mathrm{LN}(x_{\text{in}}))\big)$.
Project the incoming gradient through the output weight and the GroupNorm
Jacobian $J_{\text{GN}}$, $J_{\text{GN}}^{\top} W_{\text{out}}^{\top}\, g_{\text{out}}$,
and split the result into heads to obtain $g_{o^{(h)}}$, the gradient with
respect to the retention output $o^{(h)}$ of Eq.~\eqref{eq:retention-forward}
(stacked over time steps). Applying the transpose of the (frozen) retention
matrix gives the gradient with respect
to the values:
\begin{equation}
    g_{V^{(h)}} = \big(R^{(h)}\big)^{\!\top} g_{o^{(h)}},
\end{equation}
i.e.\ step $j$ collects $\sum_{t\ge j} R^{(h)}_{t,j}\,g_{o^{(h)}_t}$.
Each head is then passed through the transpose of its value weight,
$(W_v^{(h)})^{\!\top} g_{V^{(h)}}$, the heads are summed, the input
LayerNorm Jacobian is applied, and the residual path is added:
$g_{\text{in}} = g_{\text{out}} + J_{\text{LN}}^{\top}\sum_h (W_v^{(h)})^{\!\top} g_{V^{(h)}}$.

The GroupNorm operates on the $[H, T']$ layout, so its statistics pool over
all $d_h\!\cdot\!T'$ entries of a head; its Jacobian therefore \emph{couples
time steps} and is block-diagonal per (sample, head) with blocks of size
$(d_h T')\times(d_h T')$, not per-timestep. Writing $\hat{x}=(x-\mu^{\mathrm{GN}}_c)/\sigma^{\mathrm{GN}}_c$
within a group $c$ (mean and standard deviation of that group) and $n_g=d_h T'$, the exact VJP is applied in closed form
without materializing the block:
\begin{equation}
  g_{\text{in}} \;=\; \frac{1}{\sigma^{\mathrm{GN}}_c}\Big(\tilde{g}
  \;-\; \overline{\tilde{g}}
  \;-\; \hat{x}\,\overline{\tilde{g}\odot\hat{x}}\Big),
  \qquad \tilde{g} = \gamma^{\mathrm{GN}}\odot g_{\text{out}},
\end{equation}
where $\overline{(\cdot)}$ averages over the $n_g$ entries of the group and
$\gamma^{\mathrm{GN}}$ enters on the \emph{output} index. (The per-position LayerNorm
Jacobians take the analogous form with statistics over the feature axis only.)

\textbf{Predictor projection backward.}
The fused state is $h_\tau = W_{\text{proj}}\, v_{\text{out},\tau}$, a linear
$D\!\to\!H$ map, so $g_{v_{\mathrm{out},\tau}} = W_{\text{proj}}^{\top}\, g_{h_\tau}\in\mathbb{R}^{D}$.

\textbf{Signal Attention backward.}
Undo the query-summation by expanding over the variable axis with the frozen
cross-variable map $\alpha$, where $V(\cdot)=W_v^{\mathrm{sa}}(\cdot)$ is the
value projection of Eq.~\eqref{eq:signal_attention}:
\begin{equation}
    g_{h^{\mathrm{latent}}_{k,\tau}} = \Big(\sum_{k'}\alpha_{k',k,\tau}\Big)\,\big(W_v^{\mathrm{sa}}\big)^{\!\top} g_{v_{\mathrm{out},\tau}},
\end{equation}
one gradient in $\mathbb{R}^{D}$ for every variable $k$ and window $\tau$; stacking
over $k$ gives $g_{H^{\mathrm{latent}}_{:,\tau}}\in\mathbb{R}^{K\times D}$.

\textbf{Graph message passing backward.}
The forward step is $H^{\mathrm{latent}} = A\,H^{\mathrm{lag}}$, so the exact backward
is the transpose of the (asymmetric) adjacency:
\begin{equation}
    g_{H^{\mathrm{lag}}_{:,\tau}} = A^{\top} g_{H^{\mathrm{latent}}_{:,\tau}}, \qquad \tau=1,\ldots,T',
\end{equation}
whose rows are the gradients $g_{h^{\mathrm{lag}}_{k,\tau}}$ with respect to the
time-lag attention outputs.

\textbf{Time-Lag Attention backward.}
For each variable $k$ and window $\tau$, with frozen attention weights
$\beta^{(k,\tau)}_{i,i'}$ (where $i$ is the query position and $i'$ the key/value
position within the window),
\begin{equation}
    g_{z^{(k)}_{\tau,w}} = \Big(\sum_{i}\beta^{(k,\tau)}_{i,w}\Big)\,\big(W_v^{(k)}\big)^{\!\top} g_{h^{\mathrm{lag}}_{k,\tau}}.
\end{equation}
Because the sliding windows overlap, the backward is a scatter-add that
accumulates the window-position gradients onto the full timeline, expanding
$T'$ windows to $T$ time steps: since $z^{(k)}_{\tau,w}=e_{k,\tau+w}+PE_w$ and the
positional encoding is constant, $g_{e_{k,t}} = \sum_{\tau+w=t}
g_{z^{(k)}_{\tau,w}}\in\mathbb{R}^{D}$ for every variable $k$ and time step $t$.

\textbf{Per-variable encoder backward.}
With ReLU mask
$M^{(k,t)}_{\text{ReLU}}=\mathbf{1}\big[W_1^{(k)}[\tilde{x}_{k,t},\,m_{k,t}]^{\top}+b_1^{(k)}>0\big]$,
\begin{equation}
    \begin{bmatrix} g_{\tilde{x}_{k,t}} \\ g_{m_{k,t}} \end{bmatrix}
      = \big(W_1^{(k)}\big)^{\!\top}\mathrm{diag}(M^{(k,t)}_{\text{ReLU}})\,\big(W_2^{(k)}\big)^{\!\top} g_{e_{k,t}} \ \in\mathbb{R}^{2}.
\end{equation}
The first entry is the gradient with respect to the physiological value and
defines $g_{k,t}\coloneqq g_{\tilde{x}_{k,t}}$; the second multiplies the mask
indicator, a constant, and is therefore booked into $b_{\text{global}}$ as one
of the sites in Eq.~\eqref{eq:bglobal}.

\textbf{Final attribution coefficients.}
Collecting $g_{k,t}$ over all $(k,t)$ gives the effective gradient of
$\hat{z}$ with respect to the imputed input $\tilde{X}$. The signed contribution is
\begin{equation}
    C_{k,t} = g_{k,t}\,\tilde{x}_{k,t}.
\end{equation}

\textbf{Measurement-level credit.}
For a fixed observation pattern the imputation of Appendix~\ref{app:forward_pass} is a linear map of the measurements with no constant term, so the sweep continues through its transpose. A measurement $x_{k,s}$ receives its own gradient, the gradient of every later missing entry that carries it forward, and its share of the mean term:
\begin{equation}
    g^{\mathrm{obs}}_{k,s} = g_{k,s}
      + \sum_{t:\,\mathrm{last}(k,t)=s} (1-m_{k,t})\,\lambda_{k,t}\,g_{k,t}
      + \frac{1}{T}\sum_{t} (1-m_{k,t})\,(1-\lambda_{k,t})\,g_{k,t},
    \qquad C^{\mathrm{obs}}_{k,s} = g^{\mathrm{obs}}_{k,s}\,x_{k,s}.
\end{equation}
Here $\mathrm{last}(k,t)$ is the last step at or before $t$ at which variable $k$ was measured. The credit is zero where nothing was measured, and $\sum_s C^{\mathrm{obs}}_{k,s}=\sum_t C_{k,t}$ for every variable, so Eq.~\eqref{eq:completeness} and $b_{\text{global}}$ are unchanged. All experiments report $C^{\mathrm{obs}}$.

\textbf{Completeness verification.}
Correctness of the backward is validated by two independent checks:
\begin{enumerate}[leftmargin=*,nosep]
\item \emph{Falsifiable completeness.} With $b_{\text{global}}$ accumulated
  independently as above, we compare
  $\hat{z}_{\text{recon}}=\sum C + b_{\text{global}}$ against $\hat{z}$ from a
  standard forward pass. A mismatch between any backward operator and the
  frozen forward is directly visible as a gap, which a bias recovered as the
  residual $\hat z-\sum C$ cannot detect.
\item \emph{Precision scaling.} In single precision the relative gap is at the
  accumulated round-off level of the seven-stage chain
  ($1.0\!\times\!10^{-5}$ on P12, $1.2\!\times\!10^{-6}$ on P19, 5-seed means over the test split;
  Table~\ref{tab:fidelity_efficiency}); re-running the identical computation in
  double precision drives it below $10^{-13}$ ($5.7\!\times\!10^{-14}$ on P12,
  $3.9\!\times\!10^{-15}$ on P19). The gap scales with machine epsilon rather
  than with any approximation term, confirming that the decomposition is exact
  up to floating-point round-off.
\end{enumerate}

\section{Time Complexity}
\label{app:time_complexity}

\textbf{Notation.} $B$: batch size; $T$: sequence length; $T'\!=\!T\!-\!W\!+\!1$:
sliding windows; $K$: clinical variables; $D$: embedding width; $H$: retention
hidden width; $W$: window size; $L$: retention layers; $n_h$: heads.

\textbf{Forward pass.}
We list each component's cost (omitting lower-order terms):

\begin{center}
\small
\renewcommand{\arraystretch}{1.2}
\begin{tabular}{@{}lll@{}}
\toprule
\textbf{Component} & \textbf{Cost} & \textbf{Source} \\
\midrule
Encoder ($K$ MLPs) & $B\,T\,K\,D^2$ & $K\!\times\!\mathrm{Linear}(D\!\to\!D)$ \\
Time-Lag Attention & $B\,K\,T'\,W(D^2\!+\!WD)$ & Q/K/V proj + $W\!\times\!W$ scores \\
Message Passing & $B\,T'\,K^2 D$ & $A\!\in\!\mathbb{R}^{K\times K}$ matmul \\
Signal Attention & $B\,T'\,K(D^2\!+\!KD)$ & Q/K/V proj + $K\!\times\!K$ scores \\
Predictor Proj & $B\,T'\,DH$ & $\mathrm{Linear}(D\!\to\!H)$ \\
Retention ($\times L$) & $L\,B\,T'(H^2\!+\!T'H)$ & 4 proj + scores + FFN \\
Temporal Attention & $B\,T'(H^2\!+\!T'H)$ & Q/K/V proj + $T'\!\times\!T'$ scores \\
Classifier & $B\,H^2$ & $\mathrm{Linear}(H\!\to\!H)$ \\
\bottomrule
\end{tabular}
\end{center}

\textbf{Attribution backward.}
The backward reuses all attention/retention weights cached during the forward and
propagates a single effective gradient $g$. Crucially, Q/K projections and
score computations are \emph{not} re-executed. Only $W_v$ projections and cached
weight transposes are needed:

\begin{center}
\small
\renewcommand{\arraystretch}{1.2}
\begin{tabular}{@{}lll@{}}
\toprule
\textbf{Component} & \textbf{Backward cost} & \textbf{Saving vs.\ forward} \\
\midrule
Encoder & $B\,T\,K\,D^2$ & $1\times$ (same) \\
Time-Lag Attn & $B\,K\,T'\,D(D\!+\!W)$ & ${\sim}W\!\times$ less expensive \\
Message Passing & $B\,T'\,K^2 D$ & $1\times$ (same) \\
Signal Attn & $B\,T'\,D(D\!+\!K)$ & ${\sim}K\!\times$ less expensive \\
Retention ($\times L$) & $L\,B\,T'(H^2\!+\!T'H)$ & ${\sim}1\!\times$ (+ Jacobian overhead) \\
Temporal Attn & $B\,(H^2\!+\!T'H)$ & ${\sim}T'\!\times$ less expensive \\
\bottomrule
\end{tabular}
\end{center}

\textbf{Comparison with IG.}
Integrated Gradients requires $n$ forward--backward passes under autograd, so the speedup is of order $n$ ($78\times$ on P12 and $49\times$ on P19 at $n{=}50$, Table~\ref{tab:fidelity_efficiency}). It can exceed $n$ because TRACE's cached-weight backward is less expensive
than a standard backward.

\textbf{Memory.}
Peak activation memory is dominated by: retention coefficients
($L\!\cdot\!B n_h T'^{\,2}$ floats), time-lag weights ($BT'W^2 K$),
signal/temporal attention maps ($BT'K^2 + BT'^{\,2}$), and the single largest
tensor: one normalization Jacobian $[B,T',H,H]$.

\section{Dataset Details}
\label{app:datasets}

\paragraph{PhysioNet-2012 (P12).}
The PhysioNet/Computing in Cardiology Challenge 2012 \citep{silva2012predicting}
targets in-hospital mortality prediction from the first 48 hours of an ICU stay.
The three public sets (a, b, and c) contain 12,000 ICU stays; after excluding 12
corrupted records, as in prior work \citep{zhang2021graph, wang2026garlic}, 11,988
patients remain, with 36 irregularly sampled clinical variables (vital signs,
laboratory tests, and the Glasgow Coma Scale) and a binary mortality label (positive rate
$14.2\%$). Each variable is observed at highly variable
rates (median observation count per variable ranges from $0$ to $55$
across the 48-hour window), making missingness a dominant structural feature.

\paragraph{PhysioNet-2019 (P19).}
The PhysioNet/Computing in Cardiology Challenge 2019
\citep{PhysioNet-challenge-2019-1.0.0} targets early prediction of sepsis, defined
by Sepsis-3 criteria. We use both public training sets (A and B; 40,336 patients,
34 variables) with hourly-binned observations over the first 48 hours; after
excluding records without any valid observation in that window, 40,331 patients
remain, each with a binary patient-level sepsis label (positive rate $7.3\%$). The extreme class imbalance and delayed label onset make AUPRC
the primary metric.

\paragraph{MIMIC-III.}
The Medical Information Mart for Intensive Care III \citep{johnson2016mimic} provides
de-identified ICU records from Beth Israel Deaconess Medical Center. Following the
preprocessing of Warpformer \citep{zhang2023warpformer}, as adopted by GARLIC
\citep{wang2026garlic}, we restrict the cohort to adult ICU patients, use the first 48
hours of each admission, and target in-hospital mortality (positive rate $11.6\%$) across 103
irregularly sampled variables. All models use the same pre-processed feature set.

\paragraph{Shared protocol.}
All three datasets are split into $80/10/10$ train/validation/test with a fixed
stratified random seed (\code{random\_state}$=0$), shared across every method and
seed. Class balance is preserved in all splits. Each variable is z-scored with
per-variable statistics of its observed entries computed over the cohort,
following the released GARLIC preprocessing \citep{wang2026garlic}; these
statistics are label-free. No patient-level data augmentation is applied. Each benchmark also ships a small set of static covariates (age,
gender, ICU type; row ``Static dim'' in Table~\ref{tab:dataset_summary}); TRACE
operates on the temporal channels and observation masks only, so static
covariates are outside the attribution scope $K\times T$.
Table~\ref{tab:dataset_summary} summarizes the key statistics.

\begin{table}[!htbp]
\centering\small
\caption{Summary statistics of the three clinical benchmarks.}
\label{tab:dataset_summary}
\begin{tabular}{lccc}
\toprule
 & \textbf{P12} & \textbf{P19} & \textbf{MIMIC-III} \\
\midrule
Samples             & 11,988   & 40,331   & 49,380   \\
Positive            & 1,707 (14.2\%) & 2,931 (7.3\%) & 5,747 (11.6\%) \\
Negative            & 10,281 (85.8\%) & 37,400 (92.7\%) & 43,633 (88.4\%) \\
$T$ (time steps)    & 215      & 49       & 200      \\
$K$ (variables)     & 36       & 34       & 103      \\
$T \times K$        & 7,740    & 1,666    & 20,600   \\
Static dim          & 9        & 6        & 2        \\
Obs.\ rate          & 5.2\%    & 14.2\%   & 1.9\%    \\
Task                & Mortality & Sepsis  & Mortality \\
\bottomrule
\end{tabular}
\end{table}

\section{Training Details and Hyperparameters}
\label{app:training}

\paragraph{Objective.}
TRACE is trained with a three-term objective: a classification loss, a
self-supervised reconstruction regularizer (the message-passing branch of
Section~\ref{sec:method}), and an $\ell_1$ sparsity penalty on the learned graph adjacency $A$,
\begin{equation}
    \mathcal{L} = \lambda_{\text{cls}}\,\mathcal{L}_{\text{cls}}
    + \mathcal{L}_{\text{rec}}
    + \lambda_{\text{graph}}\,\lVert A\rVert_1 ,
\end{equation}
where $\mathcal{L}_{\text{cls}}$ is the binary cross-entropy on the mortality /
sepsis label, $\mathcal{L}_{\text{rec}}$ is the masked MSE reconstruction of the
observed inputs (its weight $\lambda_{\text{rec}}$ is fixed to $1$), and $\lVert A\rVert_1$ encourages a
sparse, clinically interpretable inter-variable graph.

\paragraph{Decoupled alternating optimization.}
The reconstruction/graph pathway and the classification pathway are optimized in an
alternating curriculum with two Adam parameter groups (separate learning rates
$\text{lr}_{\text{rec}}$, $\text{lr}_{\text{cls}}$ and weight decays
$\text{wd}_{\text{rec}}$, $\text{wd}_{\text{cls}}$). Training begins in a
\emph{reconstruction} stage minimizing
$\mathcal{L}_{\text{rec}}+\lambda_{\text{cls}}\mathcal{L}_{\text{cls}}+\lambda_{\text{graph}}\lVert A\rVert_1$; when validation has not improved
for more than \code{patience} epochs the model reloads its best checkpoint and switches to a
\emph{prediction} stage minimizing $\lambda_{\text{cls}}\mathcal{L}_{\text{cls}}$
with only the signal attention, the projection, the retention stack, the temporal attention and the classifier trainable; later reconstruction stages update only the remaining parameters. The two stages alternate
until early stopping.

\paragraph{Protocol.}
All models use a $5$-seed protocol with seeds $\{100,101,102,103,104\}$ on a
single fixed stratified split (\code{random\_state}$=0$, shared across every method and seed
to enable paired comparison). Within a run, the retained checkpoint is the one with
the lowest validation \emph{classification} loss
($\lambda_{\text{cls}}\mathcal{L}_{\text{cls}}$); the learning rate follows
\code{ReduceLROnPlateau} (factor $0.5$, patience $3$), and early stopping triggers,
after a warm-up, once the validation classification loss has not improved for more than
\code{early\_stopping} epochs.\footnote{All five seeds reuse a single frozen
configuration per dataset; no per-seed tuning is performed.}

\paragraph{Hyperparameter search.}
For a fair comparison with GARLIC, on P12 and P19 TRACE keeps GARLIC's architecture and training schedule and tunes only three settings, the classifier learning rate, its weight decay and the number of retention layers, on an 18-point grid (Table~\ref{tab:search-space}). The point with the highest validation AUPRC on seed 100 is then trained with five seeds. GARLIC is tuned on a grid of the same size and axes (Appendix~\ref{app:baselines}). On MIMIC-III, TRACE uses one retention layer, with a learning rate of $2\times10^{-4}$ and weight decay of $10^{-4}$ for the classifier. The selected configuration per dataset is in
Table~\ref{tab:trace-hparams}.

\begin{table}[H]
\centering
\footnotesize
\begin{minipage}[t]{0.59\linewidth}
\vspace{0pt}
\centering
\caption{TRACE hyperparameter search space (P12, P19)}
\label{tab:search-space}
\setlength{\tabcolsep}{4pt}
\begin{tabular}{@{}ll@{}}
\toprule
Hyperparameter & Range \\
\midrule
\leavevmode window, feature, hidden size & \leavevmode fixed (GARLIC) \\
\leavevmode batch size, $\lambda_{\text{graph}}$, $\text{lr}_{\text{rec}}$, $\text{wd}_{\text{rec}}$ & \leavevmode fixed (GARLIC) \\
\leavevmode heads, $\lambda_{\text{cls}}$ & \leavevmode fixed ($8$, $5$) \\
\leavevmode layers & \leavevmode$\{1,2\}$ P12; $\{1,3\}$ P19 \\
\leavevmode$\text{lr}_{\text{cls}}$ & \leavevmode$\{1,3,10\}\!\times\!10^{-5}$ P12; $\{1,3,10\}\!\times\!10^{-4}$ P19 \\
\leavevmode$\text{wd}_{\text{cls}}$ & \leavevmode$\{10^{-5},10^{-4},10^{-3}\}$ \\
\leavevmode grid & \leavevmode$3\times3\times2=18$ points \\
\bottomrule
\end{tabular}
\end{minipage}
\hfill
\begin{minipage}[t]{0.39\linewidth}
\vspace{0pt}
\centering
\caption{Selected TRACE configuration}
\label{tab:trace-hparams}
\setlength{\tabcolsep}{2.5pt}
\begin{tabular}{@{}lccc@{}}
\toprule
Hyperparameter & P12 & P19 & MIMIC-III \\
\midrule
heads          & 8 & 8 & 8 \\
layers         & 2 & 1 & 1 \\
hidden\_size   & 128 & 512 & 128 \\
feature\_dim   & 16 & 32 & 32 \\
window\_size   & 3 & 9 & 7 \\
batch\_size    & 64 & 256 & 64 \\
$\lambda_{\text{cls}}$ & 5 & 5 & 20 \\
$\lambda_{\text{graph}}$ & 0.01 & 0.01 & 0.01 \\
epochs (cap)   & 100 & 100 & 100 \\
warm-up / early stop & 40 / 10 & 40 / 10 & 40 / 10 \\
stage patience & 3 & 3 & 5 \\
$\text{lr}_{\text{cls}}$ & $1\mathrm{e}{-4}$ & $1\mathrm{e}{-3}$ & $2\mathrm{e}{-4}$ \\
$\text{lr}_{\text{rec}}$ & $1\mathrm{e}{-3}$ & $1\mathrm{e}{-3}$ & $3\mathrm{e}{-4}$ \\
$\text{wd}_{\text{cls}}$ & $1\mathrm{e}{-4}$ & $1\mathrm{e}{-3}$ & $1\mathrm{e}{-4}$ \\
$\text{wd}_{\text{rec}}$ & $5\mathrm{e}{-4}$ & $1\mathrm{e}{-4}$ & $1\mathrm{e}{-4}$ \\
\bottomrule
\end{tabular}
\end{minipage}
\end{table}

\begin{figure}[H]
\centering
\includegraphics[width=\textwidth]{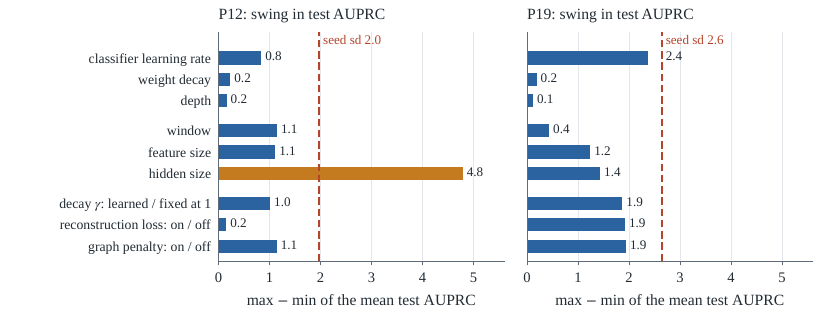}
\caption{Swing of the mean test AUPRC when one setting is varied. Dashed: seed standard deviation of the final model.}
\label{fig:sensitivity}
\end{figure}

\paragraph{Sensitivity.}
Figure~\ref{fig:sensitivity} shows how far the mean test AUPRC moves when one setting is varied. The three tuned settings vary over the 18-point grid, the three architecture settings over a 32-point grid (window $\{3,5,7,9\}$, feature size $\{16,32\}$, hidden size $\{64,128,256,512\}$), and the decay and the two auxiliary losses over the ablations of Appendix~\ref{app:additional}. Seventeen of the eighteen swings are smaller than the seed-to-seed standard deviation of the final model. The exception is the hidden size on P12, which TRACE does not tune and takes from GARLIC's configuration.

\section{Reproduction Details}
\label{app:repro}

\paragraph{Code and data.}
Code is available at \url{https://github.com/kcheng0407/trace}.
The repository
is organized as follows:
\begingroup\small
\begin{verbatim}
trace/
|-- data/                       # Preprocessing
|-- ours/
|   |-- model.py                # TRACE architecture
|   |-- attribution.py          # Exact decomposition and IG
|   |-- verify_completeness.py  # Independent-bias completeness check
|   |-- train.py                # Alternating optimization training loop
|   |-- utils.py                # Loading, split, normalization
|   `-- scripts/train.sh        # Per-dataset training launcher
|-- tests/                      # Numerical tests
|-- requirements.txt
`-- README.md
\end{verbatim}
\endgroup
We evaluate on PhysioNet-2012 (P12), PhysioNet-2019 (P19), and MIMIC-III. P12 and
P19 are publicly available from \url{https://physionet.org}; MIMIC-III requires
credentialed access \citep{johnson2016mimic}.

\paragraph{Reproducing results.}
To train TRACE on P12 with the paper's 5-seed protocol:
\begin{verbatim}
pip install -r requirements.txt
for seed in 100 101 102 103 104; do
  bash ours/scripts/train.sh "$seed"
done
\end{verbatim}
The number of heads and layers is set through environment variables and the other
hyperparameters through command-line flags (Table~\ref{tab:trace-hparams}).
Checkpoints are saved to \code{models/} and reused by all downstream evaluations.
The gROAR sweep retrains from scratch on masked data as required by the protocol.

\paragraph{Environment.}
Python 3.12 and PyTorch 2.11. Models were trained on NVIDIA H100/H200 and RTX~5090 GPUs, and attribution timings are measured on the RTX~5090 (32\,GB). Minimum dependency versions
are listed in \code{requirements.txt}.

\section{Baseline Reproduction and Hyperparameter Search}
\label{app:baselines}

\paragraph{Shared protocol.}
We run the non-GARLIC baselines on the same stratified $80/10/10$ split (\code{random\_state=0}) and the same five seeds, to keep the comparison paired. Each baseline is tuned on the validation split over the grid of Table~\ref{tab:baseline-grids}, and Table~\ref{tab:baseline-best} lists the selected configurations.

\begin{table}[!htbp]
\centering\small
\caption{Selected baseline configurations}
\label{tab:baseline-best}
\begin{tabularx}{\linewidth}{@{}l *{3}{>{\raggedright\arraybackslash}X}@{}}
\toprule
Model & P12 & P19 & MIMIC-III \\
\midrule
GRU-D        & hid $32$, lat $64$ & hid $100$, lat $64$ & hid $64$, lat $20$ \\
Raindrop     & d\_ob $4$, nh $2$, lr $1\mathrm{e}{-4}$ & d\_ob $2$, nh $2$, lr $5\mathrm{e}{-4}$ & d\_ob $2$, nh $2$, lr $1\mathrm{e}{-4}$ \\
mTAND        & heads $4$, $H{=}20$, lr $1\mathrm{e}{-3}$ & heads $4$, $H{=}128$, lr $5\mathrm{e}{-4}$ & heads $2$, $H{=}64$, lr $1\mathrm{e}{-3}$ \\
MTSFormer    & $L{=}2$, nh $4$, lr $1\mathrm{e}{-4}$ & $L{=}4$, nh $2$, lr $1\mathrm{e}{-3}$ & $L{=}4$, nh $4$, lr $5\mathrm{e}{-4}$ \\
PatchTST     & $d{=}128$, $L{=}2$, pl $8$, lr $1\mathrm{e}{-3}$ & $d{=}128$, $L{=}4$, pl $8$, lr $1\mathrm{e}{-3}$ & $d{=}128$, $L{=}4$, pl $16$, lr $1\mathrm{e}{-3}$ \\
iTransformer & $d{=}128$, $L{=}2$, lr $1\mathrm{e}{-3}$, wd $1\mathrm{e}{-4}$ & $d{=}128$, $L{=}3$, lr $1\mathrm{e}{-3}$, wd $1\mathrm{e}{-4}$ & $d{=}256$, $L{=}3$, lr $5\mathrm{e}{-4}$, wd $1\mathrm{e}{-4}$ \\
IMV-LSTM     & $d{=}64$, lr $5\mathrm{e}{-3}$, bs $64$ & $d{=}64$, lr $1\mathrm{e}{-2}$, bs $64$ & $d{=}64$, lr $5\mathrm{e}{-3}$, bs $64$ \\
RETAIN       & $p{=}128$, $m{=}64$, lr $1\mathrm{e}{-3}$ & $p{=}128$, $m{=}128$, lr $1\mathrm{e}{-3}$ & $p{=}64$, $m{=}128$, lr $5\mathrm{e}{-4}$ \\
GARLIC       & \leavevmode lr $1\mathrm{e}{-5}$, wd $1\mathrm{e}{-4}$, $L{=}2$ & \leavevmode lr $3\mathrm{e}{-4}$, wd $1\mathrm{e}{-5}$, $L{=}1$ & hid $128$, feat $16$, win $5$ \\
\textbf{TRACE (ours)} & \leavevmode lr $1\mathrm{e}{-4}$, wd $1\mathrm{e}{-4}$, $L{=}2$ & \leavevmode lr $1\mathrm{e}{-3}$, wd $1\mathrm{e}{-3}$, $L{=}1$ & heads $8$, layers $1$, win $7$ \\
\bottomrule
\end{tabularx}
\end{table}

\begin{table}[!htbp]
\centering\small
\caption{Baseline hyperparameter grids}
\label{tab:baseline-grids}
\renewcommand{\arraystretch}{1.25}
\begin{tabularx}{\linewidth}{@{}l >{\raggedright\arraybackslash}X c@{}}
\toprule
Model & Axes (fixed settings omitted) & \#cfg \\
\midrule
GRU-D & hidden $\in\{32,50,64,100\}$, latent $\in\{10,20,32,64\}$; lr $=1\mathrm{e}{-3}$ & $16$ \\
Raindrop & d $\in\{2,4\}$, nhead $\in\{1,2,4\}$, lr $\in\{1\mathrm{e}{-4},5\mathrm{e}{-4},1\mathrm{e}{-3}\}$; nlayers $=2$ & $18$ \\
mTAND & heads $\in\{1,2,4\}$, hidden $\in\{20,32,64,128\}$, lr $\in\{1\mathrm{e}{-4},5\mathrm{e}{-4},1\mathrm{e}{-3}\}$ & $36$ \\
MTSFormer & n\_layers $\in\{2,3,4\}$, n\_head $\in\{1,2,4\}$, lr $\in\{1\mathrm{e}{-4},5\mathrm{e}{-4},1\mathrm{e}{-3}\}$ & $27$ \\
PatchTST & d $\in\{128,256\}$, e $\in\{2,3,4\}$, patch\_len $\in\{8,16\}$, lr $\in\{1\mathrm{e}{-4},5\mathrm{e}{-4},1\mathrm{e}{-3}\}$ & $36$ \\
iTransformer & d / e same as above, wd $\in\{1\mathrm{e}{-5},1\mathrm{e}{-4}\}$, lr $\in\{1\mathrm{e}{-4},5\mathrm{e}{-4},1\mathrm{e}{-3}\}$ & $36$ \\
IMV-LSTM & h / b $\in\{64,128\}$, lr $\in\{1\mathrm{e}{-3},5\mathrm{e}{-3},1\mathrm{e}{-2}\}$, wd $\in\{1\mathrm{e}{-5},1\mathrm{e}{-4},1\mathrm{e}{-3}\}$ & $36$ \\
RETAIN & $p\in\{64,128,256\}$, $m{=}q\in\{64,128,256\}$, lr $\in\{1\mathrm{e}{-4},5\mathrm{e}{-4},1\mathrm{e}{-3}\}$ & $27$ \\
GARLIC & \leavevmode lr $\in\{3\text{ values}\}$, wd $\in\{1\mathrm{e}{-5},1\mathrm{e}{-4},1\mathrm{e}{-3}\}$, GRU layers $\in\{1,2\}$ & \leavevmode$18$ \\
\textbf{TRACE (ours)} & \leavevmode lr $\in\{3\text{ values}\}$, wd $\in\{1\mathrm{e}{-5},1\mathrm{e}{-4},1\mathrm{e}{-3}\}$, layers $\in\{2\text{ values}\}$ & \leavevmode$18$ \\
\bottomrule
\end{tabularx}
\end{table}

\paragraph{GARLIC.}
TRACE shares GARLIC's front end, with the signal attention grouped per time step in both models. For a fair comparison, on P12 and P19 we adopt GARLIC's architecture hyperparameters as they are and do not retune them. Both models are tuned only on an 18-point grid over the same three axes (classifier learning rate, its weight decay and the number of layers), selected by validation AUPRC. On MIMIC-III GARLIC keeps its published configuration.

\section{Full gROAR Tables}
\label{app:groar_tables}
Tables~\ref{tab:interpretability} and \ref{tab:same_model_topk} give the full data behind Figure~\ref{fig:groar}.

\begin{table}[H]
\caption{Interpretability assessment via gROAR on P12 and P19. Page's $L$ tests the monotone trend full $>$ Top-50 $>$ \ldots $>$ Top-10 \citep{page1963ordered}; TOST tests equivalence between Top-50 and Full with margins $\pm4\%$/$\pm8\%$ for AUROC/AUPRC \citep{schuirmann1987comparison}; margin rationale in Appendix~\ref{app:stats}. (${}^*$: $p < 0.05$; ${}^{**}$: $p < 0.005$)}
\label{tab:interpretability}
\centering
\scriptsize
\setlength{\tabcolsep}{2pt}
\renewcommand{\arraystretch}{0.9}

\begin{subtable}[t]{\textwidth}
\centering
\caption{P12 AUROC/AUPRC (mean $\pm$ std)}
\makebox[\textwidth][c]{%
\begin{tabular}{lcccccccc}
\toprule
& \multicolumn{2}{c}{IMV-LSTM} & \multicolumn{2}{c}{RETAIN} & \multicolumn{2}{c}{GARLIC} & \multicolumn{2}{c}{Ours} \\
\cmidrule(lr){2-3} \cmidrule(lr){4-5} \cmidrule(lr){6-7} \cmidrule(lr){8-9}
Retain & AUROC & AUPRC & AUROC & AUPRC & AUROC & AUPRC & AUROC & AUPRC \\
\midrule
Top 10 & 64.50 $\pm$ 2.91 & 26.54 $\pm$ 3.75 & 79.93 $\pm$ 0.69 & 41.54 $\pm$ 1.67 & 71.02 $\pm$ 2.34 & 32.54 $\pm$ 3.32 & \textbf{85.76 $\pm$ 0.82} & \textbf{53.55 $\pm$ 2.65} \\
Top 20 & 71.56 $\pm$ 6.89 & 32.37 $\pm$ 7.73 & 81.76 $\pm$ 1.46 & 42.82 $\pm$ 3.81 & 77.04 $\pm$ 1.90 & 39.61 $\pm$ 2.81 & \textbf{85.61 $\pm$ 0.44} & \textbf{55.76 $\pm$ 0.98} \\
Top 30 & 76.04 $\pm$ 2.85 & 37.73 $\pm$ 3.35 & 82.00 $\pm$ 1.38 & 43.86 $\pm$ 1.56 & 80.33 $\pm$ 2.93 & 45.77 $\pm$ 5.48 & \textbf{85.65 $\pm$ 0.76} & \textbf{55.55 $\pm$ 2.09} \\
Top 40 & 72.49 $\pm$ 5.22 & 33.22 $\pm$ 7.41 & 83.02 $\pm$ 0.83 & 46.05 $\pm$ 2.80 & 83.85 $\pm$ 0.82 & 52.22 $\pm$ 2.07 & \textbf{86.51 $\pm$ 0.48} & \textbf{57.73 $\pm$ 1.46} \\
Top 50 & 74.88 $\pm$ 2.69 & 36.76 $\pm$ 3.07 & 83.71 $\pm$ 0.94 & 46.49 $\pm$ 3.80 & 83.44 $\pm$ 2.02 & 51.05 $\pm$ 4.29 & \textbf{85.52 $\pm$ 0.40} & \textbf{55.67 $\pm$ 0.63} \\
Full & 80.21 $\pm$ 1.24 & 43.58 $\pm$ 2.43 & 83.45 $\pm$ 1.28 & 48.40 $\pm$ 2.21 & 84.87 $\pm$ 1.01 & 53.82 $\pm$ 3.26 & \textbf{86.83 $\pm$ 0.90} & \textbf{58.87 $\pm$ 1.97} \\
\midrule
Page's $L$ $p$ & $< 0.005$ ** & $< 0.005$ ** & $< 0.005$ ** & $< 0.005$ ** & $< 0.005$ ** & $< 0.005$ ** & 0.041 * & $< 0.005$ ** \\
TOST $p$ & 0.818 X & 0.251 X & $< 0.005$ ** & 0.025 * & 0.022 * & 0.018 * & $< 0.005$ ** & $< 0.005$ ** \\
\bottomrule
\end{tabular}%
}
\end{subtable}
\vspace{0pt}

\begin{subtable}[t]{\textwidth}
\centering
\caption{P19 AUROC/AUPRC (mean $\pm$ std)}
\makebox[\textwidth][c]{%
\begin{tabular}{lcccccccc}
\toprule
& \multicolumn{2}{c}{IMV-LSTM} & \multicolumn{2}{c}{RETAIN} & \multicolumn{2}{c}{GARLIC} & \multicolumn{2}{c}{Ours} \\
\cmidrule(lr){2-3} \cmidrule(lr){4-5} \cmidrule(lr){6-7} \cmidrule(lr){8-9}
Retain & AUROC & AUPRC & AUROC & AUPRC & AUROC & AUPRC & AUROC & AUPRC \\
\midrule
Top 10 & 73.19 $\pm$ 6.85 & 20.79 $\pm$ 5.69 & 76.54 $\pm$ 1.74 & 23.98 $\pm$ 1.96 & 82.65 $\pm$ 2.74 & 34.93 $\pm$ 6.92 & \textbf{87.15 $\pm$ 2.07} & \textbf{45.90 $\pm$ 6.81} \\
Top 20 & 76.46 $\pm$ 7.52 & 26.50 $\pm$ 6.22 & 80.39 $\pm$ 0.61 & 28.53 $\pm$ 2.56 & 89.25 $\pm$ 0.72 & 46.56 $\pm$ 3.30 & \textbf{89.63 $\pm$ 1.47} & \textbf{53.19 $\pm$ 2.58} \\
Top 30 & 80.42 $\pm$ 4.55 & 34.27 $\pm$ 7.99 & 80.62 $\pm$ 0.81 & 28.96 $\pm$ 4.80 & \textbf{90.75 $\pm$ 0.89} & 52.88 $\pm$ 2.31 & 90.57 $\pm$ 0.87 & \textbf{54.49 $\pm$ 3.08} \\
Top 40 & 83.68 $\pm$ 2.95 & 39.83 $\pm$ 5.79 & 81.55 $\pm$ 0.40 & 31.15 $\pm$ 2.71 & \textbf{91.26 $\pm$ 0.37} & \textbf{56.47 $\pm$ 1.41} & 91.01 $\pm$ 0.42 & 55.53 $\pm$ 1.27 \\
Top 50 & 82.05 $\pm$ 4.80 & 36.08 $\pm$ 8.99 & 81.70 $\pm$ 1.76 & 30.84 $\pm$ 3.54 & \textbf{91.43 $\pm$ 0.66} & \textbf{57.60 $\pm$ 1.75} & 91.22 $\pm$ 0.46 & 56.44 $\pm$ 0.58 \\
Full & 88.20 $\pm$ 0.83 & 48.34 $\pm$ 1.11 & 86.23 $\pm$ 0.74 & 45.45 $\pm$ 1.91 & 91.34 $\pm$ 0.36 & 57.73 $\pm$ 1.59 & \textbf{91.54 $\pm$ 0.47} & \textbf{58.93 $\pm$ 2.64} \\
\midrule
Page's $L$ $p$ & $< 0.005$ ** & $< 0.005$ ** & $< 0.005$ ** & $< 0.005$ ** & $< 0.005$ ** & $< 0.005$ ** & $< 0.005$ ** & $< 0.005$ ** \\
TOST $p$ & 0.850 X & 0.841 X & 0.842 X & 0.997 X & $< 0.005$ ** & $< 0.005$ ** & $< 0.005$ ** & $< 0.005$ ** \\
\bottomrule
\end{tabular}%
}
\end{subtable}
\end{table}

\begin{table}[H]
\caption{Attribution comparison on the TRACE checkpoint. Four attribution
methods rank the Top-$k$\% and retrain on retained Top-$k$\% data (the gROAR protocol). Page's $L$ tests the monotone trend; TOST tests equivalence between Top-50 and Full, margins $\pm4\%$/$\pm8\%$ for AUROC/AUPRC (rationale: Appendix~\ref{app:stats}). (${}^*$: $p < 0.05$; ${}^{**}$: $p < 0.005$)}
\label{tab:same_model_topk}
\centering
\scriptsize
\setlength{\tabcolsep}{2pt}
\renewcommand{\arraystretch}{1.13}

\begin{subtable}[t]{\textwidth}
\centering
\caption{P12 AUROC/AUPRC (mean $\pm$ std)}
\makebox[\textwidth][c]{%
\begin{tabular}{lcccccccc}
\toprule
& \multicolumn{2}{c}{Random} & \multicolumn{2}{c}{Attention-based} & \multicolumn{2}{c}{IG ($n{=}32$)} & \multicolumn{2}{c}{TRACE} \\
\cmidrule(lr){2-3} \cmidrule(lr){4-5} \cmidrule(lr){6-7} \cmidrule(lr){8-9}
Retain & AUROC & AUPRC & AUROC & AUPRC & AUROC & AUPRC & AUROC & AUPRC \\
\midrule
Top 10 & 77.26 $\pm$ 2.44 & 41.29 $\pm$ 3.61 & 75.32 $\pm$ 2.11 & 40.11 $\pm$ 1.12 & 84.14 $\pm$ 2.36 & 52.05 $\pm$ 5.02 & \textbf{85.76 $\pm$ 0.82} & \textbf{53.55 $\pm$ 2.65} \\
Top 20 & 80.83 $\pm$ 0.99 & 46.38 $\pm$ 1.85 & 81.56 $\pm$ 0.89 & 48.41 $\pm$ 0.70 & 85.50 $\pm$ 0.70 & 53.79 $\pm$ 3.43 & \textbf{85.61 $\pm$ 0.44} & \textbf{55.76 $\pm$ 0.98} \\
Top 30 & 82.82 $\pm$ 1.09 & 49.80 $\pm$ 2.05 & 84.36 $\pm$ 0.57 & 53.70 $\pm$ 2.04 & \textbf{85.92 $\pm$ 0.55} & \textbf{55.96 $\pm$ 1.79} & 85.65 $\pm$ 0.76 & 55.55 $\pm$ 2.09 \\
Top 40 & 83.58 $\pm$ 1.18 & 51.46 $\pm$ 1.63 & 85.17 $\pm$ 0.63 & 54.52 $\pm$ 0.77 & 85.78 $\pm$ 1.07 & 55.58 $\pm$ 2.98 & \textbf{86.51 $\pm$ 0.48} & \textbf{57.73 $\pm$ 1.46} \\
Top 50 & 84.13 $\pm$ 0.67 & 53.30 $\pm$ 1.11 & \textbf{85.79 $\pm$ 0.77} & 55.85 $\pm$ 1.60 & 85.62 $\pm$ 0.56 & \textbf{56.12 $\pm$ 1.22} & 85.52 $\pm$ 0.40 & 55.67 $\pm$ 0.63 \\
Full & 86.83 $\pm$ 0.90 & 58.87 $\pm$ 1.97 & 86.83 $\pm$ 0.90 & 58.87 $\pm$ 1.97 & 86.83 $\pm$ 0.90 & 58.87 $\pm$ 1.97 & 86.83 $\pm$ 0.90 & 58.87 $\pm$ 1.97 \\
\midrule
Page's $L$ & $< 0.005$ ** & $< 0.005$ ** & $< 0.005$ ** & $< 0.005$ ** & $< 0.005$ ** & $< 0.005$ ** & 0.041 * & $< 0.005$ ** \\
TOST & 0.024 * & 0.016 * & $< 0.005$ ** & $< 0.005$ ** & $< 0.005$ ** & $< 0.005$ ** & $< 0.005$ ** & $< 0.005$ ** \\
\bottomrule
\end{tabular}%
}
\end{subtable}
\end{table}

\begin{table}[H]
\ContinuedFloat
\captionsetup{labelsep=space}
\caption[]{\emph{(continued)}}
\centering
\scriptsize
\setlength{\tabcolsep}{2pt}
\renewcommand{\arraystretch}{1.13}
\begin{subtable}[t]{\textwidth}
\centering
\caption{P19 AUROC/AUPRC (mean $\pm$ std)}
\makebox[\textwidth][c]{%
\begin{tabular}{lcccccccc}
\toprule
& \multicolumn{2}{c}{Random} & \multicolumn{2}{c}{Attention-based} & \multicolumn{2}{c}{IG ($n{=}32$)} & \multicolumn{2}{c}{TRACE} \\
\cmidrule(lr){2-3} \cmidrule(lr){4-5} \cmidrule(lr){6-7} \cmidrule(lr){8-9}
Retain & AUROC & AUPRC & AUROC & AUPRC & AUROC & AUPRC & AUROC & AUPRC \\
\midrule
Top 10 & 68.56 $\pm$ 7.19 & 18.02 $\pm$ 6.84 & 80.87 $\pm$ 3.93 & 32.81 $\pm$ 8.47 & 86.81 $\pm$ 2.26 & 44.73 $\pm$ 7.65 & \textbf{87.15 $\pm$ 2.07} & \textbf{45.90 $\pm$ 6.81} \\
Top 20 & 78.38 $\pm$ 5.19 & 28.61 $\pm$ 10.69 & 88.59 $\pm$ 1.32 & 45.01 $\pm$ 5.73 & 89.57 $\pm$ 1.00 & 52.26 $\pm$ 2.69 & \textbf{89.63 $\pm$ 1.47} & \textbf{53.19 $\pm$ 2.58} \\
Top 30 & 79.34 $\pm$ 4.44 & 28.66 $\pm$ 10.04 & 90.01 $\pm$ 0.86 & 50.96 $\pm$ 4.35 & 90.22 $\pm$ 0.63 & \textbf{54.69 $\pm$ 1.29} & \textbf{90.57 $\pm$ 0.87} & 54.49 $\pm$ 3.08 \\
Top 40 & 85.05 $\pm$ 5.06 & 41.49 $\pm$ 10.28 & 90.83 $\pm$ 0.30 & 53.99 $\pm$ 2.58 & 90.99 $\pm$ 0.28 & \textbf{56.51 $\pm$ 1.14} & \textbf{91.01 $\pm$ 0.42} & 55.53 $\pm$ 1.27 \\
Top 50 & 88.72 $\pm$ 0.58 & 48.68 $\pm$ 1.96 & 91.09 $\pm$ 0.36 & 55.95 $\pm$ 1.98 & 91.09 $\pm$ 0.53 & 56.21 $\pm$ 2.32 & \textbf{91.22 $\pm$ 0.46} & \textbf{56.44 $\pm$ 0.58} \\
Full & 91.54 $\pm$ 0.47 & 58.93 $\pm$ 2.64 & 91.54 $\pm$ 0.47 & 58.93 $\pm$ 2.64 & 91.54 $\pm$ 0.47 & 58.93 $\pm$ 2.64 & 91.54 $\pm$ 0.47 & 58.93 $\pm$ 2.64 \\
\midrule
Page's $L$ & $< 0.005$ ** & $< 0.005$ ** & $< 0.005$ ** & $< 0.005$ ** & $< 0.005$ ** & $< 0.005$ ** & $< 0.005$ ** & $< 0.005$ ** \\
TOST & 0.005 * & 0.944 X & $< 0.005$ ** & 0.010 * & $< 0.005$ ** & $< 0.005$ ** & $< 0.005$ ** & $< 0.005$ ** \\
\bottomrule
\end{tabular}%
}
\end{subtable}
\end{table}

\begin{figure}[H]
\centering
\includegraphics[width=\textwidth]{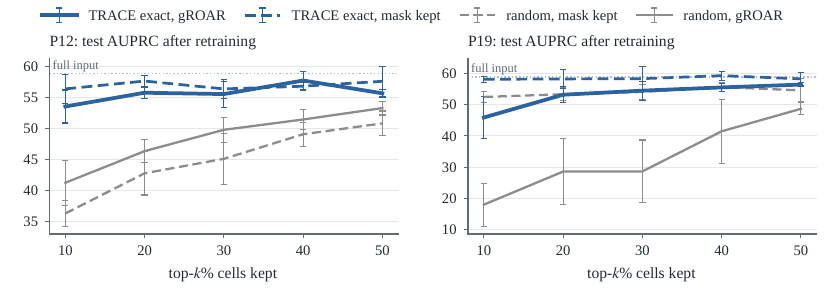}
\caption{gROAR against the mask-kept control. Solid: value and mask removed (gROAR). Dashed: values removed, mask kept, so every method sees the identical mask. Mean $\pm$ std over five seeds.}
\label{fig:valueonly}
\end{figure}

\paragraph{Mask-kept control.}
gROAR removes a measurement completely, its value and its mask. To check that the gap between exact attribution and random selection does not come from the mask, we repeat the sweep with a control that removes only the values and keeps the mask, so every method sees the same mask (Figure~\ref{fig:valueonly}, Table~\ref{tab:valueonly}).

The gap does not come from the mask. Exact attribution beats random selection in 25 of 25 seed-and-budget pairs on each dataset, and on P12 the gap widens at every budget. The control also shows why gROAR removes the mask. On P19 a random 10\% of the values reaches 52.5 AUPRC with the mask kept and 18.0 under gROAR, against 58.1 and 45.9 for exact attribution. A mask left in place carries the informative missingness of the original observations to every ranking, which leaves less for a ranking to win.

\begin{table}[H]
\centering\scriptsize
\caption{gROAR and the mask-kept control: test AUPRC (mean $\pm$ std over five seeds). Margin $=$ exact $-$ random.}
\label{tab:valueonly}
\setlength{\tabcolsep}{2.5pt}
\begin{tabular}{@{}llrrrrr@{}}\toprule
 & & $k{=}10$ & $20$ & $30$ & $40$ & $50$\\\midrule
P12 AUPRC & TRACE exact, gROAR & 53.55 $\pm$ 2.65 & 55.76 $\pm$ 0.98 & 55.55 $\pm$ 2.09 & 57.73 $\pm$ 1.46 & 55.67 $\pm$ 0.63\\
P12 AUPRC & TRACE exact, mask kept & 56.38 $\pm$ 2.35 & 57.64 $\pm$ 0.97 & 56.38 $\pm$ 1.57 & 56.81 $\pm$ 0.63 & 57.60 $\pm$ 2.38\\
P12 AUPRC & random, gROAR & 41.29 $\pm$ 3.61 & 46.38 $\pm$ 1.85 & 49.80 $\pm$ 2.05 & 51.46 $\pm$ 1.63 & 53.30 $\pm$ 1.11\\
P12 AUPRC & random, mask kept & 36.35 $\pm$ 2.01 & 42.82 $\pm$ 3.49 & 45.14 $\pm$ 4.12 & 49.09 $\pm$ 1.95 & 50.84 $\pm$ 1.99\\
 & margin, gROAR / mask kept & $+12.26$ / $+20.03$ & $+9.39$ / $+14.82$ & $+5.75$ / $+11.24$ & $+6.26$ / $+7.72$ & $+2.37$ / $+6.77$\\
\midrule
P19 AUPRC & TRACE exact, gROAR & 45.90 $\pm$ 6.81 & 53.19 $\pm$ 2.58 & 54.49 $\pm$ 3.08 & 55.53 $\pm$ 1.27 & 56.44 $\pm$ 0.58\\
P19 AUPRC & TRACE exact, mask kept & 58.12 $\pm$ 0.94 & 58.24 $\pm$ 2.93 & 58.33 $\pm$ 3.90 & 59.29 $\pm$ 1.46 & 58.27 $\pm$ 2.12\\
P19 AUPRC & random, gROAR & 18.02 $\pm$ 6.84 & 28.61 $\pm$ 10.69 & 28.66 $\pm$ 10.04 & 41.49 $\pm$ 10.28 & 48.68 $\pm$ 1.96\\
P19 AUPRC & random, mask kept & 52.48 $\pm$ 1.77 & 53.34 $\pm$ 2.12 & 54.08 $\pm$ 2.42 & 55.62 $\pm$ 1.45 & 54.58 $\pm$ 3.70\\
 & margin, gROAR / mask kept & $+27.88$ / $+5.64$ & $+24.58$ / $+4.90$ & $+25.84$ / $+4.25$ & $+14.04$ / $+3.67$ & $+7.75$ / $+3.69$\\
\bottomrule\end{tabular}
\end{table}

\section{Ablation on Perturbation Strategies}
\label{app:perturbation}

\paragraph{Motivation.}
Prior interpretable-ICU work evaluates attribution with a single-point
remove-and-retrain at a fixed budget (retain the Top-50\%, Bottom-50\%, or
Random-50\% most-attributed cells, retrain, and read the AUROC/AUPRC change)
\citep{wang2026garlic}. Table~\ref{tab:top50bottom50} shows the
comparison between GARLIC's attention-based attribution and TRACE's attribution under this protocol. At the 50\% budget the two Top-50 models are within noise of each other (the separation between the attributions appears at small budgets, Table~\ref{tab:same_model_topk}), yet on P12 GARLIC's Bottom-50 drops more, seemingly
suggesting a more concentrated, faithful attribution. This paradox prompted a
rigorous error analysis.

\begin{table}[!htbp]
\centering\small
\caption{Top-50 / Bottom-50 / Random-50 comparison on the same TRACE checkpoint
(mean $\pm$ std, 5 seeds; same checkpoints and pipeline as Tables~\ref{tab:interpretability}--\ref{tab:same_model_topk}). Page's $L$ tests the monotone trend All $>$ Top50 $>$
Random50 $>$ Bottom50; TOST tests equivalence between Top-50 and Full ($\pm4\%$/$\pm8\%$).
(${}^*$: $p < 0.05$; ${}^{**}$: $p < 0.005$)}
\label{tab:top50bottom50}
\setlength{\tabcolsep}{3pt}
\begin{tabular}{llcccc}
\toprule
& & \multicolumn{2}{c}{P12} & \multicolumn{2}{c}{P19} \\
\cmidrule(lr){3-4} \cmidrule(lr){5-6}
Method & Condition & AUROC & AUPRC & AUROC & AUPRC \\
\midrule
\multirow{6}{*}{Attention-based}
 & All       & 86.83 $\pm$ 0.90 & 58.87 $\pm$ 1.97 & 91.54 $\pm$ 0.47 & 58.93 $\pm$ 2.64 \\
 & Top50     & 85.79 $\pm$ 0.77 & 55.85 $\pm$ 1.60 & 91.09 $\pm$ 0.36 & 55.95 $\pm$ 1.98 \\
 & Random50  & 84.13 $\pm$ 0.67 & 53.30 $\pm$ 1.11 & 88.72 $\pm$ 0.58 & 48.68 $\pm$ 1.96 \\
 & Bottom50  & 69.37 $\pm$ 1.65 & 29.88 $\pm$ 1.99 & 79.71 $\pm$ 3.41 & 38.20 $\pm$ 7.41 \\
\cmidrule(lr){2-6}
 & Equivalence & $< 0.005$ ** & $< 0.005$ ** & $< 0.005$ ** & 0.010 * \\
 & Monotone    & $< 0.005$ ** & $< 0.005$ ** & $< 0.005$ ** & $< 0.005$ ** \\
\midrule
\multirow{6}{*}{Ours}
 & All       & 86.83 $\pm$ 0.90 & 58.87 $\pm$ 1.97 & 91.54 $\pm$ 0.47 & 58.93 $\pm$ 2.64 \\
 & Top50     & 85.52 $\pm$ 0.40 & 55.67 $\pm$ 0.63 & 91.22 $\pm$ 0.46 & 56.44 $\pm$ 0.58 \\
 & Random50  & 84.13 $\pm$ 0.67 & 53.30 $\pm$ 1.11 & 88.72 $\pm$ 0.58 & 48.68 $\pm$ 1.96 \\
 & Bottom50  & 75.75 $\pm$ 1.25 & 34.34 $\pm$ 2.66 & 81.46 $\pm$ 2.64 & 36.49 $\pm$ 4.40 \\
\cmidrule(lr){2-6}
 & Equivalence & $< 0.005$ ** & $< 0.005$ ** & $< 0.005$ ** & $< 0.005$ ** \\
 & Monotone    & $< 0.005$ ** & $< 0.005$ ** & $< 0.005$ ** & $< 0.005$ ** \\
\bottomrule
\end{tabular}
\end{table}

\paragraph{The paradox.}
Both methods pass the monotone trend and equivalence tests. However, on P12 GARLIC's
Bottom-50 drops far more dramatically (AUROC $69.37$ vs.\ ours $75.75$).
Na\"ively, this suggests GARLIC's attribution is ``better concentrated''. We show
below that this interpretation is incorrect: the large Bottom-50 drop is an
artifact of \emph{variable extinction}, not superior attribution quality.

\begin{figure}[H]
\centering
\begin{subfigure}[t]{0.93\linewidth}
\centering
\includegraphics[width=\linewidth]{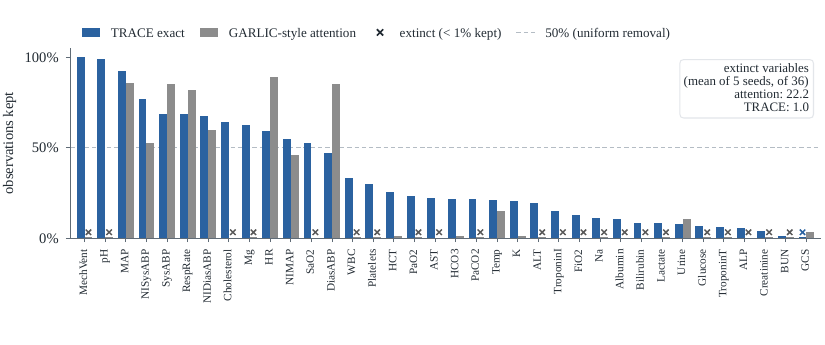}
\caption{P12 (36 variables)}
\end{subfigure}\\[4pt]
\begin{subfigure}[t]{0.93\linewidth}
\centering
\includegraphics[width=\linewidth]{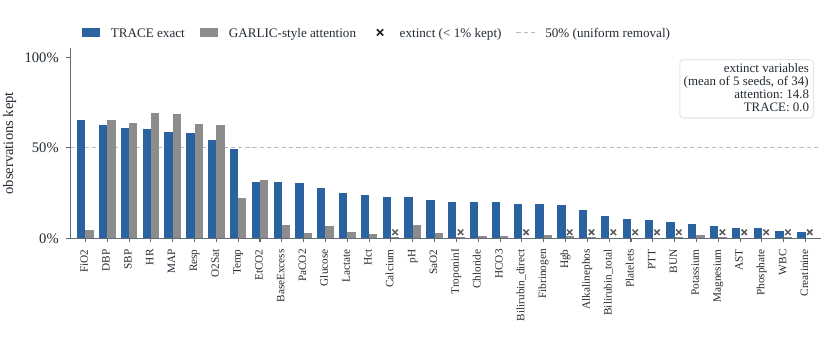}
\caption{P19 (34 variables)}
\end{subfigure}
\caption{Per-variable observation survival under Bottom-50\% masking. The dashed
line at 50\% marks uniform removal; crosses mark \emph{extinct} variables, which keep less than $1\%$ of their observations. GARLIC-style attention drives $22$ of $36$ variables extinct on P12 and $15$ of $34$ on P19 (means over five seeds), whereas TRACE's attribution spreads importance more evenly ($1/36$ on P12, $0/34$ on P19), preserving a usable input distribution.}
\label{fig:starvation}
\end{figure}

\paragraph{Variable extinction (Figure~\ref{fig:starvation}).}
If we examine \emph{which} cells are removed under Bottom-50\%, we find that
GARLIC's attention-based attribution pushes a large share of the variables into
near-total removal. On P12, 22 of 36 variables are \emph{extinct}, keeping less than 1\% of their observations (mean over five seeds); on P19, 15 of 34 are. Under TRACE's attribution, 1 of 36 and 0 of 34 are. The contrast holds at every looser threshold: below 10\%, attention leaves 27 and 26 variables, against 11 and 9 for TRACE. The Bottom-50\% protocol
therefore conflates two effects: (i)~the masked cells were genuinely important,
versus (ii)~the masking destroyed the input distribution itself. GARLIC's large
Bottom-50 drop is driven by (ii), not (i). A single-point Top/Bottom-50\%
comparison is confounded by the \emph{shape} of the attribution distribution.

\begin{figure}[H]
\centering
\begin{subfigure}[t]{0.48\textwidth}
\centering
\includegraphics[width=\linewidth]{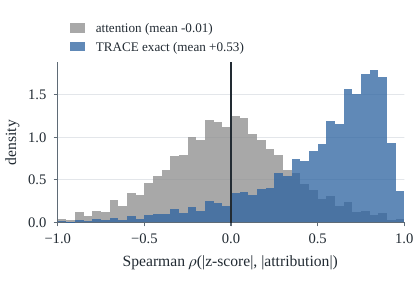}
\caption{P12}
\end{subfigure}\hfill
\begin{subfigure}[t]{0.48\textwidth}
\centering
\includegraphics[width=\linewidth]{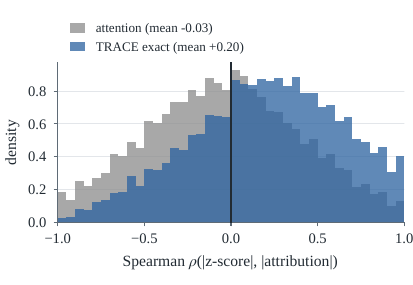}
\caption{P19}
\end{subfigure}
\caption{Distribution of the Spearman correlation over (patient, variable) pairs, $\rho(|\text{z-score}|,
|\text{attribution}|)$ for TRACE (blue) and GARLIC-style attention (grey). TRACE's attributions are positively correlated with deviation from the population norm on both datasets, while attention weights are uncorrelated.}
\label{fig:correlation}
\end{figure}

\paragraph{What makes a good attribution?}
Before proposing an alternative evaluation, we ask: what should a faithful clinical
attribution look like? If an attribution method assigns importance to observations
that are truly informative for predicting the outcome, then variables far from the
population norm (high absolute z-score) should receive high attribution magnitude. In other words, we think anomalous values carry more predictive signal. We quantify this by computing the
Spearman correlation $\rho(|\text{z-score}|,\, |\text{attribution}|)$ per variable
per patient, then plotting the distribution of these correlations
(Figure~\ref{fig:correlation}).

On P12, TRACE reaches a mean Spearman $\rho = 0.53$ (median $0.64$, $79\%$ of the pairs above $0.3$), a strong positive alignment between attribution magnitude and clinical severity. GARLIC-style attention is uncorrelated (mean $-0.01$, median $-0.02$, $18\%$ above $0.3$). On P19 the same contrast holds: TRACE mean $0.20$ (median $0.22$, $43\%$ above $0.3$) against attention mean $-0.03$ (median $-0.04$, $23\%$ above $0.3$). The correlations are computed on the test split of the Table~\ref{tab:performance} checkpoints, five seeds, over all (patient, variable) pairs with at least five observations. TRACE highlights abnormal observations; attention weights bear no systematic relationship to clinical severity.

\paragraph{Design principle of gROAR.}
Given that Bottom-50\% is confounded and the z-score analysis confirms TRACE's
attribution is clinically meaningful, we need a protocol that directly tests
\emph{ranking ability}: can the attribution correctly order inputs from most to
least informative? Inspired by ROAR \citep{hooker2019benchmark}, we retain only the
Top-$k$\% most-attributed cells for $k\in\{10,20,30,40,50\}$, mask the rest,
retrain from scratch, and measure retained performance. This protocol always retains the same \emph{number} of observations regardless
of concentration. If an attribution is faithful, Top-$k$ should substantially
outperform a random mask of the same size, and the closer it is to the full model, the better its attribution is.

\paragraph{Results.}
Table~\ref{tab:topk-attn} reports the Top-$k$ sweep for
each interpretable model alongside its random control. The key finding is that
the existing interpretable models \emph{cannot consistently outperform random
masking}: among the four models, TRACE's attribution is the only one that beats random at \emph{every} $k$ on
\emph{both} datasets and metrics.

\FloatBarrier
\begin{table}[!htbp]
\caption{gROAR sweep (each model retrained on its own masked data; mean $\pm$ std \%, 5 seeds). \emph{attr} = built-in attribution; \emph{rand} = random mask. Page's $L$ tests the monotone trend; TOST tests equivalence between Top-50 and Full ($\pm4\%$/$\pm8\%$). (${}^*$: $p < 0.05$; ${}^{**}$: $p < 0.005$; X: fail)}
\label{tab:topk-attn}
\centering\fontsize{7}{8}\selectfont %
\setlength{\tabcolsep}{1.8pt}
\renewcommand{\arraystretch}{1.0}

\begin{subtable}[t]{\textwidth}
\centering
\caption*{\textbf{(a) RETAIN}}
\makebox[\textwidth][c]{%
\begin{tabular}{lcccccccc}
\toprule
& \multicolumn{4}{c}{P12} & \multicolumn{4}{c}{P19} \\
\cmidrule(lr){2-5} \cmidrule(lr){6-9}
& \multicolumn{2}{c}{attr} & \multicolumn{2}{c}{rand} & \multicolumn{2}{c}{attr} & \multicolumn{2}{c}{rand} \\
\cmidrule(lr){2-3} \cmidrule(lr){4-5} \cmidrule(lr){6-7} \cmidrule(lr){8-9}
Retain & AUROC & AUPRC & AUROC & AUPRC & AUROC & AUPRC & AUROC & AUPRC \\
\midrule
Top 10 & \textbf{79.93{\tiny$\pm$0.69}} & \textbf{41.54{\tiny$\pm$1.67}} & 73.50{\tiny$\pm$1.35} & 35.94{\tiny$\pm$2.84} & \textbf{76.54{\tiny$\pm$1.74}} & 23.98{\tiny$\pm$1.96} & 75.98{\tiny$\pm$1.45} & \textbf{24.03{\tiny$\pm$4.18}} \\
Top 20 & \textbf{81.76{\tiny$\pm$1.46}} & \textbf{42.82{\tiny$\pm$3.81}} & 77.81{\tiny$\pm$3.04} & 38.13{\tiny$\pm$2.68} & 80.39{\tiny$\pm$0.61} & 28.53{\tiny$\pm$2.56} & \textbf{82.66{\tiny$\pm$1.15}} & \textbf{36.79{\tiny$\pm$1.50}} \\
Top 30 & \textbf{82.00{\tiny$\pm$1.38}} & \textbf{43.86{\tiny$\pm$1.56}} & 80.64{\tiny$\pm$1.11} & 42.92{\tiny$\pm$3.75} & 80.62{\tiny$\pm$0.81} & 28.96{\tiny$\pm$4.80} & \textbf{84.62{\tiny$\pm$0.66}} & \textbf{39.86{\tiny$\pm$2.44}} \\
Top 40 & \textbf{83.02{\tiny$\pm$0.83}} & \textbf{46.05{\tiny$\pm$2.80}} & 81.72{\tiny$\pm$1.15} & 43.46{\tiny$\pm$1.35} & 81.55{\tiny$\pm$0.40} & 31.15{\tiny$\pm$2.71} & \textbf{84.86{\tiny$\pm$0.88}} & \textbf{42.00{\tiny$\pm$2.60}} \\
Top 50 & \textbf{83.71{\tiny$\pm$0.94}} & \textbf{46.49{\tiny$\pm$3.80}} & 82.18{\tiny$\pm$0.86} & 45.49{\tiny$\pm$1.64} & 81.70{\tiny$\pm$1.76} & 30.84{\tiny$\pm$3.54} & \textbf{84.83{\tiny$\pm$0.85}} & \textbf{42.05{\tiny$\pm$2.36}} \\
Full  & 83.45{\tiny$\pm$1.28} & 48.40{\tiny$\pm$2.21} & 83.45{\tiny$\pm$1.28} & 48.40{\tiny$\pm$2.21} & 86.23{\tiny$\pm$0.74} & 45.45{\tiny$\pm$1.91} & 86.23{\tiny$\pm$0.74} & 45.45{\tiny$\pm$1.91} \\
\midrule
Page's $L$ & $<$0.005** & $<$0.005** & $<$0.005** & $<$0.005** & $<$0.005** & $<$0.005** & $<$0.005** & $<$0.005** \\
TOST & 0.004** & 0.025* & $<$0.005** & $<$0.005** & 0.842\,X & 0.997\,X & $<$0.005** & $<$0.005** \\
\bottomrule
\end{tabular}%
}
\end{subtable}
\vspace{1pt}

\begin{subtable}[t]{\textwidth}
\centering
\caption*{\textbf{(b) IMV-LSTM}}
\makebox[\textwidth][c]{%
\begin{tabular}{lcccccccc}
\toprule
& \multicolumn{4}{c}{P12} & \multicolumn{4}{c}{P19} \\
\cmidrule(lr){2-5} \cmidrule(lr){6-9}
& \multicolumn{2}{c}{attr} & \multicolumn{2}{c}{rand} & \multicolumn{2}{c}{attr} & \multicolumn{2}{c}{rand} \\
\cmidrule(lr){2-3} \cmidrule(lr){4-5} \cmidrule(lr){6-7} \cmidrule(lr){8-9}
Retain & AUROC & AUPRC & AUROC & AUPRC & AUROC & AUPRC & AUROC & AUPRC \\
\midrule
Top 10 & \textbf{64.50{\tiny$\pm$2.91}} & \textbf{26.54{\tiny$\pm$3.75}} & 62.67{\tiny$\pm$3.82} & 25.49{\tiny$\pm$4.88} & \textbf{73.19{\tiny$\pm$6.85}} & \textbf{20.79{\tiny$\pm$5.69}} & 55.20{\tiny$\pm$0.84} & 9.26{\tiny$\pm$0.38} \\
Top 20 & \textbf{71.56{\tiny$\pm$6.89}} & \textbf{32.37{\tiny$\pm$7.73}} & 67.02{\tiny$\pm$5.07} & 25.95{\tiny$\pm$4.08} & \textbf{76.46{\tiny$\pm$7.52}} & \textbf{26.50{\tiny$\pm$6.22}} & 69.34{\tiny$\pm$8.43} & 17.67{\tiny$\pm$7.26} \\
Top 30 & \textbf{76.04{\tiny$\pm$2.85}} & \textbf{37.73{\tiny$\pm$3.35}} & 65.97{\tiny$\pm$4.10} & 24.87{\tiny$\pm$3.93} & \textbf{80.42{\tiny$\pm$4.55}} & \textbf{34.27{\tiny$\pm$7.99}} & 76.56{\tiny$\pm$6.40} & 27.31{\tiny$\pm$8.27} \\
Top 40 & \textbf{72.49{\tiny$\pm$5.22}} & \textbf{33.22{\tiny$\pm$7.41}} & 66.99{\tiny$\pm$3.65} & 26.93{\tiny$\pm$4.73} & \textbf{83.68{\tiny$\pm$2.95}} & \textbf{39.83{\tiny$\pm$5.79}} & 79.64{\tiny$\pm$2.82} & 30.50{\tiny$\pm$5.49} \\
Top 50 & \textbf{74.88{\tiny$\pm$2.69}} & \textbf{36.76{\tiny$\pm$3.07}} & 69.13{\tiny$\pm$6.92} & 32.19{\tiny$\pm$9.32} & 82.05{\tiny$\pm$4.80} & 36.08{\tiny$\pm$8.99} & \textbf{83.73{\tiny$\pm$0.86}} & \textbf{39.15{\tiny$\pm$1.56}} \\
Full  & 80.21{\tiny$\pm$1.24} & 43.58{\tiny$\pm$2.43} & 80.21{\tiny$\pm$1.24} & 43.58{\tiny$\pm$2.43} & 88.20{\tiny$\pm$0.83} & 48.34{\tiny$\pm$1.11} & 88.20{\tiny$\pm$0.83} & 48.34{\tiny$\pm$1.11} \\
\midrule
Page's $L$ & $<$0.005** & $<$0.005** & $<$0.005** & 0.006* & $<$0.005** & $<$0.005** & $<$0.005** & $<$0.005** \\
TOST & 0.818\,X & 0.251\,X & 0.969\,X & 0.811\,X & 0.850\,X & 0.841\,X & 0.794\,X & 0.899\,X \\
\bottomrule
\end{tabular}%
}
\end{subtable}
\vspace{1pt}

\begin{subtable}[t]{\textwidth}
\centering
\caption*{\textbf{(c) GARLIC}}
\makebox[\textwidth][c]{%
\begin{tabular}{lcccccccc}
\toprule
& \multicolumn{4}{c}{P12} & \multicolumn{4}{c}{P19} \\
\cmidrule(lr){2-5} \cmidrule(lr){6-9}
& \multicolumn{2}{c}{attr} & \multicolumn{2}{c}{rand} & \multicolumn{2}{c}{attr} & \multicolumn{2}{c}{rand} \\
\cmidrule(lr){2-3} \cmidrule(lr){4-5} \cmidrule(lr){6-7} \cmidrule(lr){8-9}
Retain & AUROC & AUPRC & AUROC & AUPRC & AUROC & AUPRC & AUROC & AUPRC \\
\midrule
Top 10 & \textbf{71.02{\tiny$\pm$2.34}} & \textbf{32.54{\tiny$\pm$3.32}} & 70.32{\tiny$\pm$5.29} & 30.86{\tiny$\pm$5.95} & \textbf{82.65{\tiny$\pm$2.74}} & \textbf{34.93{\tiny$\pm$6.92}} & 73.12{\tiny$\pm$5.91} & 21.28{\tiny$\pm$6.34} \\
Top 20 & 77.04{\tiny$\pm$1.90} & 39.61{\tiny$\pm$2.81} & \textbf{79.61{\tiny$\pm$1.16}} & \textbf{43.34{\tiny$\pm$2.68}} & \textbf{89.25{\tiny$\pm$0.72}} & \textbf{46.56{\tiny$\pm$3.30}} & 85.49{\tiny$\pm$1.19} & 42.18{\tiny$\pm$3.66} \\
Top 30 & \textbf{80.33{\tiny$\pm$2.93}} & \textbf{45.77{\tiny$\pm$5.48}} & 79.65{\tiny$\pm$3.44} & 43.84{\tiny$\pm$5.77} & \textbf{90.75{\tiny$\pm$0.89}} & \textbf{52.88{\tiny$\pm$2.31}} & 86.46{\tiny$\pm$0.88} & 45.27{\tiny$\pm$2.18} \\
Top 40 & \textbf{83.85{\tiny$\pm$0.82}} & \textbf{52.22{\tiny$\pm$2.07}} & 82.89{\tiny$\pm$0.72} & 49.78{\tiny$\pm$1.75} & \textbf{91.26{\tiny$\pm$0.37}} & \textbf{56.47{\tiny$\pm$1.41}} & 88.24{\tiny$\pm$1.09} & 49.19{\tiny$\pm$2.75} \\
Top 50 & 83.44{\tiny$\pm$2.02} & 51.05{\tiny$\pm$4.29} & \textbf{83.96{\tiny$\pm$0.69}} & \textbf{52.74{\tiny$\pm$1.48}} & \textbf{91.43{\tiny$\pm$0.66}} & \textbf{57.60{\tiny$\pm$1.75}} & 88.96{\tiny$\pm$0.72} & 50.34{\tiny$\pm$2.40} \\
Full  & 84.87{\tiny$\pm$1.01} & 53.82{\tiny$\pm$3.26} & 84.87{\tiny$\pm$1.01} & 53.82{\tiny$\pm$3.26} & 91.34{\tiny$\pm$0.36} & 57.73{\tiny$\pm$1.59} & 91.34{\tiny$\pm$0.36} & 57.73{\tiny$\pm$1.59} \\
\midrule
Page's $L$ & $<$0.005** & $<$0.005** & $<$0.005** & $<$0.005** & $<$0.005** & $<$0.005** & $<$0.005** & $<$0.005** \\
TOST & 0.022* & 0.018* & 0.006* & 0.007* & $<$0.005** & $<$0.005** & $<$0.005** & 0.308\,X \\
\bottomrule
\end{tabular}%
}
\end{subtable}
\vspace{1pt}

\begin{subtable}[t]{\textwidth}
\centering
\caption*{\textbf{(d) TRACE (Ours)}}
\makebox[\textwidth][c]{%
\begin{tabular}{lcccccccc}
\toprule
& \multicolumn{4}{c}{P12} & \multicolumn{4}{c}{P19} \\
\cmidrule(lr){2-5} \cmidrule(lr){6-9}
& \multicolumn{2}{c}{attr} & \multicolumn{2}{c}{rand} & \multicolumn{2}{c}{attr} & \multicolumn{2}{c}{rand} \\
\cmidrule(lr){2-3} \cmidrule(lr){4-5} \cmidrule(lr){6-7} \cmidrule(lr){8-9}
Retain & AUROC & AUPRC & AUROC & AUPRC & AUROC & AUPRC & AUROC & AUPRC \\
\midrule
Top 10 & \textbf{85.76{\tiny$\pm$0.82}} & \textbf{53.55{\tiny$\pm$2.65}} & 77.26{\tiny$\pm$2.44} & 41.29{\tiny$\pm$3.61} & \textbf{87.15{\tiny$\pm$2.07}} & \textbf{45.90{\tiny$\pm$6.81}} & 68.56{\tiny$\pm$7.19} & 18.02{\tiny$\pm$6.84} \\
Top 20 & \textbf{85.61{\tiny$\pm$0.44}} & \textbf{55.76{\tiny$\pm$0.98}} & 80.83{\tiny$\pm$0.99} & 46.38{\tiny$\pm$1.85} & \textbf{89.63{\tiny$\pm$1.47}} & \textbf{53.19{\tiny$\pm$2.58}} & 78.38{\tiny$\pm$5.19} & 28.61{\tiny$\pm$10.69} \\
Top 30 & \textbf{85.65{\tiny$\pm$0.76}} & \textbf{55.55{\tiny$\pm$2.09}} & 82.82{\tiny$\pm$1.09} & 49.80{\tiny$\pm$2.05} & \textbf{90.57{\tiny$\pm$0.87}} & \textbf{54.49{\tiny$\pm$3.08}} & 79.34{\tiny$\pm$4.44} & 28.66{\tiny$\pm$10.04} \\
Top 40 & \textbf{86.51{\tiny$\pm$0.48}} & \textbf{57.73{\tiny$\pm$1.46}} & 83.58{\tiny$\pm$1.18} & 51.46{\tiny$\pm$1.63} & \textbf{91.01{\tiny$\pm$0.42}} & \textbf{55.53{\tiny$\pm$1.27}} & 85.05{\tiny$\pm$5.06} & 41.49{\tiny$\pm$10.28} \\
Top 50 & \textbf{85.52{\tiny$\pm$0.40}} & \textbf{55.67{\tiny$\pm$0.63}} & 84.13{\tiny$\pm$0.67} & 53.30{\tiny$\pm$1.11} & \textbf{91.22{\tiny$\pm$0.46}} & \textbf{56.44{\tiny$\pm$0.58}} & 88.72{\tiny$\pm$0.58} & 48.68{\tiny$\pm$1.96} \\
Full  & 86.83{\tiny$\pm$0.90} & 58.87{\tiny$\pm$1.97} & 86.83{\tiny$\pm$0.90} & 58.87{\tiny$\pm$1.97} & 91.54{\tiny$\pm$0.47} & 58.93{\tiny$\pm$2.64} & 91.54{\tiny$\pm$0.47} & 58.93{\tiny$\pm$2.64} \\
\midrule
Page's $L$ & 0.041* & $<$0.005** & $<$0.005** & $<$0.005** & $<$0.005** & $<$0.005** & $<$0.005** & $<$0.005** \\
TOST & $<$0.005** & $<$0.005** & 0.024* & 0.016* & $<$0.005** & $<$0.005** & 0.005* & 0.944\,X \\
\bottomrule
\end{tabular}%
}
\end{subtable}
\end{table}

\begin{figure}[H]
\centering
\includegraphics[width=0.92\linewidth]{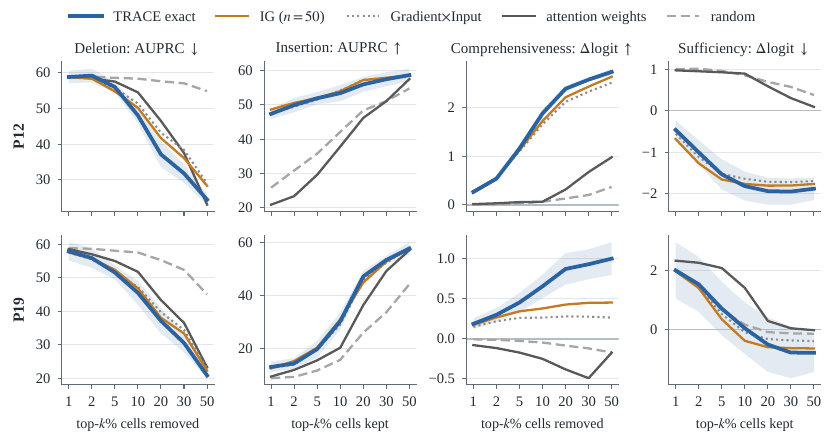}
\caption{Perturbation tests on the trained model, without retraining. Deletion and insertion: test AUPRC after the top-$k$\% cells are removed, or are the only ones kept. Comprehensiveness and sufficiency: drop of the predicted-class logit. Mean over five seeds; the band is $\pm 1$ std for TRACE.}
\label{fig:perturbation}
\end{figure}

\FloatBarrier
\paragraph{Perturbation tests without retraining.}
gROAR retrains a model on the selected cells. To measure the influence of the selected cells on the trained model itself, we add perturbation tests on the Table~\ref{tab:performance} checkpoints without retraining (Figure~\ref{fig:perturbation}, Table~\ref{tab:perturbation}). Cells are ranked per patient, and a removed cell is set to not measured. Deletion and insertion rank cells by magnitude. Comprehensiveness and sufficiency rank them by their credit towards the predicted class, or by magnitude for attention weights, which carry no sign. \emph{Deletion} removes the top-$k$\% cells and \emph{insertion} keeps only the top-$k$\% cells, both scored by test AUPRC \citep{petsiuk2018rise}. \emph{Comprehensiveness} and \emph{sufficiency} are the drop of the predicted-class logit when the top-$k$\% cells are removed, or are the only ones kept \citep{deyoung2020eraser}.

Against IG, Gradient$\times$Input, attention and random, exact attribution has the lowest deletion area and the largest comprehensiveness on both datasets and is level with IG on insertion and sufficiency, in one backward pass where IG needs 50. Attention weights reach a comprehensiveness of $0.49$ on P12, against $2.23$ for exact attribution, and fall below random selection on P19.

\begin{table}[H]
\centering\scriptsize
\caption{Perturbation tests without retraining: area under each curve of Figure~\ref{fig:perturbation} for $k\le50\%$ (mean $\pm$ std over five seeds).}
\label{tab:perturbation}
\begin{tabular}{@{}lrrrr@{}}\toprule
Method & Deletion$\downarrow$ & Insertion$\uparrow$ & Comprehensiveness$\uparrow$ & Sufficiency$\downarrow$\\\midrule
\multicolumn{5}{@{}l}{\emph{P12}}\\
\textbf{TRACE exact} & 37.23 $\pm$ 1.69 & 55.98 $\pm$ 1.80 & 2.23 $\pm$ 0.03 & $-$1.82 $\pm$ 0.31\\
IG ($n{=}50$) & 40.46 $\pm$ 3.33 & 56.50 $\pm$ 1.93 & 2.11 $\pm$ 0.16 & $-$1.74 $\pm$ 0.27\\
Gradient$\times$Input & 41.86 $\pm$ 3.52 & 56.44 $\pm$ 1.94 & 2.02 $\pm$ 0.16 & $-$1.65 $\pm$ 0.25\\
attention weights & 41.69 $\pm$ 1.46 & 46.17 $\pm$ 0.94 & 0.49 $\pm$ 0.09 & 0.50 $\pm$ 0.13\\
random & 57.13 $\pm$ 1.78 & 47.59 $\pm$ 1.96 & 0.18 $\pm$ 0.06 & 0.66 $\pm$ 0.15\\
\midrule
\multicolumn{5}{@{}l}{\emph{P19}}\\
\textbf{TRACE exact} & 35.20 $\pm$ 2.22 & 44.81 $\pm$ 0.99 & 0.82 $\pm$ 0.17 & $-$0.37 $\pm$ 0.77\\
IG ($n{=}50$) & 36.81 $\pm$ 3.52 & 44.34 $\pm$ 1.51 & 0.42 $\pm$ 0.11 & $-$0.41 $\pm$ 0.11\\
Gradient$\times$Input & 37.55 $\pm$ 3.36 & 44.06 $\pm$ 1.36 & 0.27 $\pm$ 0.13 & $-$0.16 $\pm$ 0.24\\
attention weights & 40.09 $\pm$ 3.54 & 39.19 $\pm$ 6.01 & $-$0.32 $\pm$ 0.13 & 0.57 $\pm$ 0.31\\
random & 53.02 $\pm$ 1.67 & 28.55 $\pm$ 2.67 & $-$0.10 $\pm$ 0.10 & 0.07 $\pm$ 0.17\\
\bottomrule\end{tabular}
\end{table}

\paragraph{Summary.}
The Top-$k$ sweep reveals a clear hierarchy: among the interpretable models, TRACE's exact decomposition is the
only native explanation that \emph{consistently} outperforms random masking across all
conditions. The rankings of the other models are unreliable. RETAIN's falls below random on P19 from the $20\%$ budget, IMV-LSTM's at $50\%$, and GARLIC's cannot be told apart from random on P12 ($23$ of $50$ paired wins). Combined with
the z-score correlation analysis (Figure~\ref{fig:correlation}), we conclude that
TRACE's attribution is both physiologically coherent and functionally faithful.

\section{Attribution Semantics and Post-hoc Baselines}
\label{app:attribution}

\paragraph{What does a ``good'' attribution look like?}
Attribution methods differ not only in \emph{how} they compute importance but in
\emph{what} the resulting scores mean. Consider three common paradigms:
\begin{itemize}[leftmargin=*,nosep]
  \item \textbf{Attention weights} $\alpha_{k,t}\in[0,1]$ sum to one and are
        non-negative by construction. They indicate \emph{relative routing} of
        information but not direction (positive vs.\ negative influence) or
        magnitude in output units \citep{jain2019attention}.
  \item \textbf{Gradient$\times$input} $\nabla_x \hat{z} \odot x$ is a first-order
        Taylor approximation; it can be signed but does not sum to the output
        difference.
  \item \textbf{Integrated Gradients} $\text{IG}(x)=(x-x')\odot\int_0^1
        \nabla \hat{z}(x'+s(x-x'))\,ds$ satisfies completeness
        \emph{in the limit} \citep{sundararajan2017axiomatic}, but the Riemann
        approximation introduces subtle discretization error ($2$--$6\%$ at
        $n{=}50$ steps) and costs $n$ forward--backward passes.
\end{itemize}

\paragraph{Discussion on attribution.}
We argue that an ideal attribution should express importance on the same scale as
the model's output, i.e., the \emph{actual contribution to the logit}. This is
analogous to reporting exam scores in points rather than percentile ranks: both
convey ordering, but points additionally convey magnitude and allow meaningful
aggregation. Concretely, if $C_{k,t}=+0.3$ and $C_{k',t'}=-0.1$, a clinician
knows that the first cell pushes the mortality logit up by $0.3$ and the second
pulls it down by $0.1$. This is a statement that non-negative attention weights or
rank-based importances cannot make.

\paragraph{What TRACE can achieve.}
TRACE's exact decomposition yields $\hat{z}=\sum_{k,t}C_{k,t}+b_{\text{global}}$, where each
$C_{k,t}=g_{k,t}\,\tilde{x}_{k,t}$ is the signed, logit-scale contribution of
input $(k,t)$. The identity holds to machine precision (Table~\ref{tab:fidelity_efficiency}) in a single backward pass, with no Riemann
discretization and no approximation. This is possible because, once frozen at the operating point, TRACE's
softmax-free retention, its elementwise activations (via exact rescale
multipliers), and its normalizations (via exact Jacobians) compose to an affine
map, so the decomposition rule is \emph{exact} rather than approximate.

\paragraph{Relation to gradient-based decompositions.}
TRACE contributes the network on which known attribution rules give an exact answer that does not depend on a linearization rule. The rules themselves are known. They are the rescale identity $f(z)=[f(z)/z]\,z$ for pointwise units \citep{shrikumar2017learning} and the bookkeeping of bias terms \citep{srinivas2019full, wang2024gradient}. Gradient$\times$input is complete only for piecewise-linear networks without biases, and on TRACE's own checkpoints it leaves a relative gap above $300\%$ (Table~\ref{tab:fidelity_efficiency}). FullGrad is complete for ReLU networks, which excludes attention and gated models. DeepLIFT needs a reference input, and on a gated recurrence its result depends on the linearization (Appendix~\ref{app:why-retnet}). Integrated Gradients needs a baseline and many passes (Table~\ref{tab:positioning}).

\begin{table}[H]
\centering\scriptsize
\caption{Properties of the explanations compared in this paper. \emph{Complete}: the scores and a bias term sum to the logit. \emph{Unique}: no reference, baseline or linearization rule has to be chosen along time.}
\label{tab:positioning}
\setlength{\tabcolsep}{3pt}
\begin{tabular}{@{}llcccccc@{}}\toprule
Explained model & Explanation & AUPRC (P12 / P19) & Signed & Complete & Unique & One pass & Beats random\\\midrule
IMV-LSTM & attention weights & 43.6 / 48.3 & $\times$ & $\times$ & \checkmark & \checkmark & $\times$\\
RETAIN & contribution scores & 48.4 / 45.5 & \checkmark & \checkmark & \checkmark & \checkmark & $\times$\\
GARLIC & attention weights & 53.8 / 57.7 & $\times$ & $\times$ & \checkmark & \checkmark & $\times$\\
GARLIC & frozen-gate decomposition (Appendix~\ref{app:why-retnet}) & 53.8 / 57.7 & \checkmark & \checkmark & $\times$ & \checkmark & --\\
TRACE & Gradient$\times$Input & 58.9 / 58.9 & \checkmark & $\times$ & \checkmark & \checkmark & --\\
TRACE & Integrated Gradients & 58.9 / 58.9 & \checkmark & $\times$ & $\times$ & $\times$ & \checkmark\\
\textbf{TRACE} & \textbf{exact decomposition} & \textbf{58.9 / 58.9} & \checkmark & \checkmark & \checkmark & \checkmark & \checkmark\\
\bottomrule\end{tabular}
\end{table}

\paragraph{What the decomposition attributes.}
The decomposition explains the function the network computes on the given input, with the attention and retention scores held at their evaluated values, the convention of conservative relevance propagation in transformers \citep{pmlr-v162-ali22a}. It applies to any number of outputs, since a head with $M$ outputs yields $M$ exact decompositions from the same forward pass. Perturbation tests on the trained model show that the value path carries the decision (Figure~\ref{fig:perturbation}).

\paragraph{Post-hoc baseline formulas.}
For completeness, the two gradient-based baselines are:
\begin{align}
  \text{Gradient}\times\text{Input:} \quad & C^{\text{grad}}_{k,t} = \frac{\partial \hat{z}}{\partial x_{k,t}}\,x_{k,t}, \\
  \text{Integrated Gradients:} \quad & C^{\text{IG}}_{k,t} = (x_{k,t}-x'_{k,t})\int_0^1 \frac{\partial \hat{z}(x'+s(x-x'))}{\partial x_{k,t}}\,ds,
\end{align}
where $x'$ is the zero (masked) baseline. Gradient$\times$input is a tangent
linearization that leaks through saturated nonlinearities; IG satisfies
completeness only in the continuous limit.

\section{Retentive Network As the Temporal Network}
\label{app:why-retnet}
\begingroup
Retention \citep{sun2023retentive} is what makes the temporal part of TRACE's attribution unique. Between two time steps it applies no pointwise nonlinearity, so the effect of a past value on a later output is a single number that needs no reference point. A GRU can also be decomposed exactly once its gates are frozen, but every time step adds a $\tanh$ that has to be linearized, and the result depends on how this is done.

\paragraph{Frozen-gate decomposition of a GRU.}
A GRU computes $h_t=(1-z_t)\odot h_{t-1}+z_t\odot\tanh(a_t)$ with $a_t=Wx_t+U(r_t\odot h_{t-1})+b$. Freezing $z_t$ and $r_t$ at their values is the analogue of freezing attention scores. What remains is the $\tanh$. Writing $\tanh(a_t)=s_t\odot a_t$ with the slope $s_t=\tanh(a_t)/a_t$ of Eq.~\eqref{eq:rescale} gives the linear recurrence
\[
  h_t = A_t h_{t-1} + B_t x_t + c_t,\qquad
  \begin{aligned}
  A_t&=\mathrm{diag}(1-z_t)+\mathrm{diag}(z_t\odot s_t)\,U\,\mathrm{diag}(r_t),\\
  B_t&=\mathrm{diag}(z_t\odot s_t)\,W,\qquad c_t=\mathrm{diag}(z_t\odot s_t)\,b,
  \end{aligned}
\]
whose unrolling decomposes $h_T$, and hence the logit, into one term per input plus a bias. This decomposition is exact, but it is not unique. With another reference $\rho$ the slope becomes $s_t(\rho)=(\tanh(a_t)-\tanh(\rho))/(a_t-\rho)$, every $A_s,B_s,c_s$ changes, and the choice enters at every step between input $j$ and output $t$. The coefficient of $x_j$ at step $t$ is the product $\big(\prod_{s=j+1}^{t}A_s\big)B_j$ of up to $T$ frozen matrices.

\paragraph{How retention resolves it.}
Retention replaces the gate by a causal weighting $D^{(h)}_{t,j}=\gamma_h^{\,t-j}$ whose decay is a learned parameter ($\gamma_h=\sigma(\theta_h)$ per head), not a function of the input. No nonlinearity and no gate lie between the values and the retention output:
\[
  o^{(h)}_t = \sum_{j \le t} R^{(h)}_{t,j}\, V^{(h)}_j, \quad R^{(h)}_{t,j} \coloneqq \Big(\tfrac{Q^{(h)}_t {K^{(h)}_j}^{\!\top}}{\sqrt{d_h}}\Big) \cdot D^{(h)}_{t,j}.
\]
Once $Q^{(h)}$ and $K^{(h)}$ are evaluated, $R^{(h)}_{t,j}$ is a fixed number and the map from the values to the output is linear. Within the retention operator the only frozen quantities are the Q/K scores, as in every attention attribution.

\begin{proposition}[Reference-free temporal coefficients]
\label{prop:uniqueness}
Fix an input and consider a temporal module mapping $\{v_j\}_{j \le t}$ to $o_t$.
\begin{enumerate}[label=(\alph*),nosep,leftmargin=*]
  \item \textbf{Retention:} If $o_t = \sum_{j} R_{t,j} v_j$ with $R_{t,j}$ held at its evaluated value (the attention convention), the coefficient of $v_j$ is $R_{t,j}$. No pointwise nonlinearity lies on the path from $v_j$ to $o_t$, so no reference point enters and the coefficient is the same under every rescale reference.
  \item \textbf{GRU:} With $z_t,r_t$ frozen and $\tanh$ linearized at reference $\rho$, $h_t=A_t(\rho)h_{t-1}+B_t(\rho)x_t+c_t(\rho)$. For every $\rho$ the unrolled recurrence is a complete decomposition, and the coefficient of $x_j$ at $t$ is $\big(\prod_{s=j+1}^{t}A_s(\rho)\big)B_j(\rho)$, which varies with $\rho$ through each of its $t-j+1$ factors.
\end{enumerate}
\end{proposition}

\begin{proof}
(a) is linearity. (b) From $\tanh(a)-\tanh(\rho)=s(\rho)\,(a-\rho)$ with $s(\rho)=(\tanh(a)-\tanh(\rho))/(a-\rho)$, substitute into the frozen recurrence and collect the terms in $h_{t-1}$, $x_t$ and the constants; unrolling gives completeness for any $\rho$. Since $\tanh$ is not affine, $s(\rho)$ is non-constant in $\rho$, so $A_t,B_t,c_t$ and the unrolled coefficients change with $\rho$.
\end{proof}

\paragraph{Measured on GARLIC's checkpoints.}
We ran the frozen-gate decomposition on GARLIC's own GRU checkpoints (the Table~\ref{tab:performance} models, five seeds, whole test split) with two rules, the zero-reference ratio $s_t=\tanh(a_t)/a_t$ and the local slope $s_t=\tanh'(a_t)$. Both sum to the logit at round-off (Table~\ref{tab:frozen-gru}). They do not agree on where the credit goes. Their top-$10\%$ sets overlap with a Jaccard index of $0.82$ on P12 and $0.68$ on P19, where $1$ means the same set. Applied to TRACE's GELU units, the same two rules leave its ranking unchanged, and its ranking is also more stable across training seeds.

\begin{table}[H]
\centering\scriptsize
\caption{TRACE (retention) against GARLIC (GRU, frozen-gate decomposition): five seeds, whole test split, mean $\pm$ std over seeds. Rank agreement: Spearman correlation of $|C|$ per patient, median over patients.}
\label{tab:frozen-gru}
\setlength{\tabcolsep}{4pt}
\begin{tabular}{@{}lcccc@{}}\toprule
 & \multicolumn{2}{c}{P12} & \multicolumn{2}{c}{P19}\\\cmidrule(lr){2-3}\cmidrule(lr){4-5}
 & TRACE & GARLIC & TRACE & GARLIC\\\midrule
Completeness gap, float32 (median relative) & $1.4\times10^{-6}$ & $1.3\times10^{-6}$ & $2.8\times10^{-7}$ & $3.5\times10^{-7}$\\
Rank agreement of the two rules & \textbf{1.000 $\pm$ 0.000} & 0.900 $\pm$ 0.054 & \textbf{1.000 $\pm$ 0.000} & 0.906 $\pm$ 0.020\\
Top-10\% overlap of the two rules (Jaccard) & \textbf{1.000 $\pm$ 0.000} & 0.818 $\pm$ 0.072 & \textbf{1.000 $\pm$ 0.000} & 0.679 $\pm$ 0.040\\
Rank agreement across training seeds & \textbf{0.82} & 0.72 & \textbf{0.87} & 0.78\\
\bottomrule\end{tabular}
\end{table}

\paragraph{Implication.}
A GRU has a family of exact decompositions, one for each way of linearizing $\tanh$, and the choice matters in practice. Retention has a single set of temporal coefficients. This costs no accuracy. TRACE is ahead of GARLIC on every cell of Table~\ref{tab:performance}.
\endgroup

\section{Statistical Tests}
\label{app:stats}

\paragraph{Page's trend test.}
To verify that the gROAR sweep produces a \emph{monotone} degradation
(full $>$ Top-50 $>$ Top-40 $>$ \ldots $>$ Top-10), we apply Page's ordered
alternatives test \citep{page1963ordered}, a non-parametric rank-based test for
monotone trends across related samples. Each of the 5 seeds provides one paired
observation at each retention level; the test statistic $L$ summarizes whether the
rank ordering is consistent with the hypothesized monotone sequence. All methods
(TRACE exact, GARLIC, RETAIN, IMV-LSTM) show a significant monotone trend
($p<0.05$ in every cell), confirming that performance degrades as the budget shrinks. Because the trend is significant for every method, the discriminative
signal is the \emph{degradation slope} and the absolute performance at small $k$,
not the existence of a trend.

\paragraph{Two One-Sided Tests (TOST) for equivalence.}
To assess whether the Top-50\%-reduced model is \emph{statistically equivalent} to
the full model, we apply the TOST procedure \citep{schuirmann1987comparison}. TOST tests
whether the mean difference falls within a pre-specified equivalence margin
$[-\Delta, +\Delta]$; rejection of both one-sided null hypotheses (at
$\alpha=0.05$) concludes equivalence. We set margins of $\pm 4\%$ (AUROC) and
$\pm 8\%$ (AUPRC), fixed before running the sweep. The AUROC margin follows the
$0.03$--$0.05$ non-inferiority margins conventional in diagnostic-accuracy
research \citep{zhou2026statistical}; the AUPRC margin is doubled because
AUPRC's cross-seed dispersion is typically two to five times that of AUROC in our runs
(Table~\ref{tab:performance}). The verdict pattern is not margin-critical:
TRACE's observed Top-50 deficits ($1.31$/$0.33$ AUROC and $3.20$/$2.50$ AUPRC
points on P12/P19) lie $2.5$--$12\times$ inside the margins, whereas the methods
that fail TOST either exceed the margin outright (IMV-LSTM: $5.3$/$6.2$ AUROC
points; RETAIN on P19: $4.5$) or exhibit seed variance too large to bound the
difference. TRACE and GARLIC achieve equivalence on all four
dataset$\times$metric cells.

\paragraph{Interpretation.}
The combination of Page's $L$ (confirms monotone degradation exists) and TOST
(quantifies how close the top-50\% reduced model is to the original full model) provides a
two-part reading: monotonicity establishes that the retained inputs matter, and equivalence at Top-50\% establishes that the top half of the
attribution captures essentially all predictive signal. The decisive comparison is with a random mask of equal size at every budget, which among the interpretable models only TRACE's ranking wins throughout (Table~\ref{tab:topk-attn}).

\section{Extended Related Work}
\label{app:related}

\subsection{Modeling Irregular Clinical Time Series}
\label{sec:rw_irregular}

Early deep learning models for sequential electronic health records used recurrent
networks such as LSTMs and GRUs to carry a hidden state across visits or time steps,
including attention-augmented recurrent predictors
\citep{choi2016retain}. A central limitation of these models in the
ICU setting is that clinical measurements are inherently irregular and
incomplete: different variables are observed at different frequencies, and
missingness is often informative rather than random. GRU-D addressed this by
incorporating elapsed-time decay and missingness masks directly into the
recurrent transition, establishing explicit modeling of informative missingness
as an important component of clinical time-series prediction
\citep{che2018recurrent}. Subsequent work pursued the same goal from complementary
angles, including learned bidirectional imputation \citep{cao2018brits}, interpolation
networks that resample onto reference grids \citep{shukla2019interpolation},
multi-time attention over reference points \citep{shukla2021multi},
event-driven recurrence \citep{neil2016phased}, and continuous-time formulations
based on latent ODEs and controlled differential equations
\citep{rubanova2019latent, kidger2020neural}. We adopt the decay-aware imputation
philosophy of GRU-D but factor it out as a standalone \emph{input-linear} step so
that it does not entangle the attribution path. Specifically, because the decay
coefficients depend only on elapsed time and learnable scalars, rather than on
the physiological values themselves, for a fixed observation pattern the mapping
from observed to imputed inputs remains linear, preserving a stable and
closed-form decomposition of each variable's contribution throughout
attribution. Recent surveys provide a broader overview of this rapidly expanding
design space \citep{sun2026review}.

\subsection{Relational and Transformer Models for Time Series}

Because clinical deterioration in the ICU often reflects coordinated dysfunction
across multiple physiological systems, modeling dependencies among variables is
as important as capturing their temporal dynamics. Graph-based models
treat physiological variables as nodes and learn their dependencies, as in
Raindrop's graph-guided propagation \citep{zhang2021graph} and graph-attentive
recurrent predictors for clinical signals \citep{piao2025garnn}. More recently, GARLIC \citep{wang2026garlic} combines graph message passing and sequential attention for ICU prediction, but its explanations are unsigned attention weights. TRACE retains GARLIC's relational front-end and substitutes the temporal core, obtaining exact, signed per-variable, per-timestep attribution without compromising predictive capacity. In parallel, Transformer architectures
\citep{vaswani2017attention} have been adapted from regular forecasting to
clinical and long-horizon settings, including patch-based encoding
\citep{nie2022time}, inverted variate-token attention
\citep{liu2024itransformer}, and multi-scale clinical modeling
\citep{zhang2023warpformer}, although their advantage over simpler baselines
for time series remains debated \citep{zeng2023transformers}.
PatchTST and iTransformer require an explicit imputation or binning front-end to process irregular clinical data. To ensure a fair and rigorous comparison, we equip these baselines with a decay imputation mechanism prior to evaluation.

\subsection{Interpretability of Clinical Sequence Models}
\label{sec:rw_interp}

Interpretability has been a parallel concern in clinical sequence modeling. Intrinsically
interpretable predictors such as RETAIN and IMV-LSTM expose attention-style
importance over time and variables \citep{choi2016retain, guo2019exploring}, in
the same spirit as intelligible additive models for healthcare
\citep{caruana2015intelligible}. Whether attention weights constitute faithful
explanations, however, remains debated. Some studies show that attention weights
can be altered without changing predictions \citep{jain2019attention}, while
others argue attention still carries explanatory signal under appropriate
constraints \citep{wiegreffe2019attention}. Post-hoc attribution offers a
model-agnostic alternative, such as Integrated Gradients with its completeness
axiom \citep{sundararajan2017axiomatic}, DeepLIFT's reference-based propagation
\citep{shrikumar2017learning, montavon2018methods}, and SHAP's additive
game-theoretic credit \citep{lundberg2017unified}. But these methods can be
perturbation-fragile
\citep{ghorbani2019interpretation}, can fail saliency sanity checks
\citep{adebayo2018sanity}, and yield rankings that depend heavily on the chosen
benchmark such as remove-and-retrain \citep{hooker2019benchmark}.
Sequence-specific variants sharpen rather than remove these limitations: FIT
scores each observation by the distribution shift it induces on the predictive
posterior \citep{NEURIPS2020_08fa4358}, Dynamask learns perturbation masks that
respect temporal coherence \citep{pmlr-v139-crabbe21a}, and TimeSHAP makes
Shapley estimation tractable on sequences only through pruning and sampling
\citep{10.1145/3447548.3467166}. All remain perturbation- or sampling-based
approximations whose cost grows with sequence length. For attention
architectures, relevance-propagation rules extend LRP through attention
\citep{chefer2021transformer}, and conservation is preserved exactly
when attention and normalization are frozen as constants \citep{pmlr-v162-ali22a}. Compounding all of this, different post-hoc methods
frequently disagree on the same prediction \citep{krishna2025disagreementproblemexplainablemachine}.
These concerns,
together with broader cautions about over-claiming interpretability
\citep{lipton2018mythos, rudin2019stop} and recent surveys of explainable AI in
healthcare \citep{sadeghi2024review} and time-series classification
\citep{theissler2022explainable}, motivate an attribution that is signed,
exact, and inexpensive rather than approximate and post hoc.

A complementary strategy makes the network itself carry its explanation.
Self-explaining neural networks (SENN) generalize linear models by learning
concept--relevance pairs whose combination is locally linear, with stability
imposed through a gradient regularizer \citep{alvarez2018towards}; B-cos
networks replace each linear transform with an alignment-promoting one, so
that the network computes an input-dependent linear map $W(x)\,x$ that
summarizes the computation exactly \citep{9879849}. TRACE belongs to
this interpretable-by-construction family but differs in where the guarantee
comes from. In SENN and B-cos the explanatory coefficients are themselves
input-dependent functions computed by the network: the linear summary is
faithful, but the mechanism producing the coefficients is not itself
explained, and stability is encouraged by regularization (SENN) rather than
structural. TRACE instead fixes the temporal coefficients \emph{by
architecture}, since its causal temporal weighting is input-independent, and
confines the remaining input dependence to attention scores frozen at
evaluation, which is what makes the temporal coefficients closed-form and
reference-free (Proposition~\ref{prop:uniqueness}) and turns a local linear summary into a
machine-precision identity on the logit. Moreover, both SENN and B-cos target
densely observed vision or tabular inputs; neither addresses irregular
sampling, informative missingness, or per-timestep credit assignment over
hundreds of steps, the regime TRACE is designed for.

\subsection{Linear State-Space and Retentive Sequence Models}
\label{sec:rw_ssm}

Outside healthcare, a new class of sequence models replaces input-dependent
recurrent gating and softmax attention with structured linear recurrences.
Representative examples include structured state-space models such as S4
\citep{gu2021efficiently}, selective state-space models such as Mamba
\citep{gu2023mamba}, and retentive networks such as RetNet
\citep{sun2023retentive}. S4's temporal mixing is governed by \emph{input-independent} coefficients, and
RetNet's by attention scores times an input-independent causal decay, with no gate
or nonlinearity between time steps. The contribution
of a past state to a future output is then a single closed-form coefficient
amenable to exact decomposition. Mamba, by contrast, re-introduces
input-dependent gating (making its state-transition matrix a function of the
current token) in order to improve content-based reasoning on language; frozen
at their values these matrices still admit an exact linear recurrence, but its
coefficients are products of $t-j$ input-dependent factors rather than a single
closed-form scalar.
TRACE therefore adopts RetNet's input-independent causal weighting rather than
Mamba's selective mechanism. To our knowledge this interpretability property of
the RetNet family has not been exploited. TRACE addresses this gap by
showing that the temporal architecture can be chosen jointly with the
attribution objective, such that exact decomposition emerges as a property of
the model itself rather than as a post-hoc approximation. More broadly, this
architecture--attribution co-design principle provides a potential direction
for developing sequence models that combine strong predictive performance with
built-in, mathematically faithful interpretability: diagnose which mechanisms
make exact credit assignment ill-posed (here, the gated nonlinear recurrence along time) and replace only those. The
diagnosis is not specific to retention or to healthcare: any sequence encoder
whose dynamic coefficients are either input-independent or can be frozen
exactly admits the same one-pass decomposition.

\section{Additional Experiments}
\label{app:additional}

\paragraph{Architecture ablations.}
We conduct architecture ablations with five seeds per arm on P12 and P19, under the protocol of Table~\ref{tab:performance} (Table~\ref{tab:ablation}). First, for the retention core, we remove the FFN, the learned decay ($\gamma=1$), and the temporal module itself (LayerNorm and pooling only). Second, we remove the other stages of the architecture: time-lag attention and signal attention (replaced by uniform weights), message passing (identity adjacency), the missing indicator, decay imputation (mean fill) and the per-variable encoders (one shared encoder). Third, we ablate the two auxiliary losses, $\lambda_{\mathrm{rec}}$ and $\lambda_{\mathrm{graph}}$. Removing the retention module costs about $2.5$ AUPRC points on both datasets, and the FFN and the learned decay each contribute. Among the other stages, message passing and decay imputation matter most on P12, and the missing indicator and time-lag attention on P19. Both loss terms help on P19.

\begin{table}[H]
\centering\scriptsize
\caption{Architecture ablations (mean $\pm$ std over five seeds; $\Delta$ against the full model).}
\label{tab:ablation}
\setlength{\tabcolsep}{2.6pt}\begin{tabular}{@{}lrrrrrrrr@{}}\toprule
 & \multicolumn{4}{c}{P12} & \multicolumn{4}{c}{P19}\\\cmidrule(lr){2-5}\cmidrule(lr){6-9}
Arm & AUROC & $\Delta$ & AUPRC & $\Delta$ & AUROC & $\Delta$ & AUPRC & $\Delta$\\\midrule
TRACE (full model) & 86.83 $\pm$ 0.90 & & 58.87 $\pm$ 1.97 & & 91.54 $\pm$ 0.47 & & 58.93 $\pm$ 2.64 & \\
\addlinespace[2pt]\multicolumn{9}{@{}l}{\emph{A. Retention core}}\\
no temporal module (LayerNorm + pooling) & 85.91 $\pm$ 0.77 & $-$0.92 & 56.35 $\pm$ 2.48 & $-$2.52 & 90.76 $\pm$ 0.85 & $-$0.78 & 56.48 $\pm$ 2.01 & $-$2.45\\
FFN off & 86.46 $\pm$ 0.43 & $-$0.37 & 56.48 $\pm$ 0.90 & $-$2.39 & 91.05 $\pm$ 0.78 & $-$0.49 & 56.08 $\pm$ 2.71 & $-$2.85\\
$\gamma=1$ (no decay) & 86.38 $\pm$ 0.84 & $-$0.45 & 57.86 $\pm$ 2.19 & $-$1.01 & 91.42 $\pm$ 0.50 & $-$0.12 & 57.06 $\pm$ 2.54 & $-$1.87\\
\addlinespace[2pt]\multicolumn{9}{@{}l}{\emph{B. Other stages}}\\
w/o time-lag attention (uniform) & 86.70 $\pm$ 0.94 & $-$0.13 & 58.91 $\pm$ 1.96 & +0.04 & 89.45 $\pm$ 2.57 & $-$2.09 & 51.32 $\pm$ 8.74 & $-$7.61\\
w/o message passing (adjacency $=I$) & 85.37 $\pm$ 0.53 & $-$1.46 & 54.41 $\pm$ 2.14 & $-$4.46 & 90.55 $\pm$ 1.51 & $-$0.99 & 55.72 $\pm$ 4.68 & $-$3.21\\
w/o signal attention (uniform) & 86.56 $\pm$ 0.42 & $-$0.27 & 58.27 $\pm$ 1.11 & $-$0.60 & 91.14 $\pm$ 0.87 & $-$0.40 & 57.97 $\pm$ 1.81 & $-$0.96\\
w/o missing indicator & 85.91 $\pm$ 0.58 & $-$0.92 & 56.62 $\pm$ 1.48 & $-$2.25 & 82.22 $\pm$ 0.87 & $-$9.32 & 33.15 $\pm$ 0.77 & $-$25.78\\
w/o decay imputation (mean fill) & 84.80 $\pm$ 0.71 & $-$2.03 & 54.85 $\pm$ 2.04 & $-$4.02 & 90.75 $\pm$ 0.85 & $-$0.79 & 57.66 $\pm$ 2.60 & $-$1.27\\
shared per-variable encoder & 86.29 $\pm$ 0.74 & $-$0.54 & 57.89 $\pm$ 1.75 & $-$0.98 & 90.36 $\pm$ 0.81 & $-$1.18 & 55.14 $\pm$ 2.53 & $-$3.79\\
\addlinespace[2pt]\multicolumn{9}{@{}l}{\emph{C. Auxiliary losses}}\\
$\lambda_{\mathrm{rec}}=0$ & 87.03 $\pm$ 0.47 & +0.20 & 59.02 $\pm$ 0.76 & +0.15 & 91.22 $\pm$ 0.33 & $-$0.32 & 57.01 $\pm$ 2.03 & $-$1.92\\
$\lambda_{\mathrm{graph}}=0$ & 86.69 $\pm$ 0.40 & $-$0.14 & 57.73 $\pm$ 1.21 & $-$1.14 & 91.18 $\pm$ 1.71 & $-$0.36 & 56.99 $\pm$ 7.22 & $-$1.94\\
\bottomrule\end{tabular}
\end{table}

\paragraph{Train-only normalization.}
TRACE and GARLIC use GARLIC's released preprocessing, which computes the normalization statistics over the whole cohort, as the released code of Latent ODE \citep{rubanova2019latent}, mTAND \citep{shukla2021multi} and Warpformer \citep{zhang2023warpformer} does on PhysioNet-2012. Table~\ref{tab:zscore} repeats the TRACE runs of Table~\ref{tab:performance} with the statistics computed on the training split only. The mean AUROC moves by at most $0.15$ points and the mean AUPRC by at most $0.80$, inside the seed standard deviation.

\begin{table}[H]
\centering\scriptsize
\caption{Whole-cohort against training-split normalization statistics: test AUROC / AUPRC of TRACE (mean $\pm$ std, five seeds).}
\label{tab:zscore}
\begin{tabular}{@{}lcccc@{}}\toprule
 & \multicolumn{2}{c}{P12} & \multicolumn{2}{c}{P19}\\\cmidrule(lr){2-3}\cmidrule(lr){4-5}
Statistics & AUROC & AUPRC & AUROC & AUPRC\\\midrule
whole cohort (Table~\ref{tab:performance}) & 86.83 $\pm$ 0.90 & 58.87 $\pm$ 1.97 & 91.54 $\pm$ 0.47 & 58.93 $\pm$ 2.64\\
training split & 86.68 $\pm$ 1.02 & 58.24 $\pm$ 2.20 & 91.56 $\pm$ 0.63 & 58.13 $\pm$ 3.15\\
\bottomrule\end{tabular}
\end{table}

\end{document}